%% file: CameraReady2027.tex
\documentclass[letterpaper]{article} 
\usepackage[preprint]{aaai2027}  
\usepackage[hyphens]{url}  
\usepackage{graphicx} 
\usepackage{natbib}  
\usepackage{caption} 
\usepackage{algorithm}
\usepackage{algorithmic}

\usepackage{newfloat}
\usepackage{listings}
\DeclareCaptionStyle{ruled}{labelfont=normalfont,labelsep=colon,strut=off} 
\floatstyle{ruled}
\newfloat{listing}{tb}{lst}{}
\floatname{listing}{Listing}

\usepackage{booktabs}

\usepackage{amsmath}
\usepackage{multirow}
\usepackage{amssymb}

\title{Beyond Joint Generation: Learning Visual--Action Consistency
in World Action Models for Cross-Embodiment Navigation}

\author{
    Yingnan Guo\textsuperscript{\rm 1,\rm 2}\equalcontrib,
    Jintao Kong\textsuperscript{\rm 2,\rm 3}\equalcontrib,
    Zedong Chu\textsuperscript{\rm 2}\corresponding\protect\thanks{Project lead.},\\
    Minghua Luo\textsuperscript{\rm 2},
    Zhicheng Liu\textsuperscript{\rm 2},
    Yanfen Shen\textsuperscript{\rm 2},
    Weihuang Chen\textsuperscript{\rm 3},\\
    Yu Zhang\textsuperscript{\rm 1}\corresponding,
    Xiaolong Wu\textsuperscript{\rm 2},
    Mu Xu\textsuperscript{\rm 2}
}

\affiliations{
    \textsuperscript{\rm 1}Zhejiang University, China\\
    \textsuperscript{\rm 2}AMAP, Alibaba Group, China\\
    \textsuperscript{\rm 3}Xi'an Jiaotong University, China\\
    chuzedong.czd@alibaba-inc.com, zhangyu80@zju.edu.cn
}

\begin{document}

\maketitle

\begin{abstract}
World action models (WAMs) jointly generate future observations and actions, yet individually plausible outputs may not describe the same physical transition. Existing consistency objectives mainly compare predicted transitions with externally specified or executed actions, leaving mismatches within freely generated visual--action pairs without a direct training objective. We formulate this failure as the Visual--Action Consistency Gap (VACG) and introduce NaviX-WAM, a navigation WAM that learns within-sample consistency throughout pre-training and reinforcement-learning post-training. NaviX-WAM represents visual observations and waypoint actions as an interleaved latent sequence in a single diffusion backbone. After bootstrapping locomotion priors from pseudo-trajectories recovered from egocentric videos, Transition-Consistent Anchor Conditioning (TCAC) randomly reveals sparse visual and action anchors and requires the model to complete the remaining sequence under a shared physical transition. Visual--Action Intra-Sample Trajectory Alignment (VISTA) then recovers ego-motion from freely generated videos and aligns it with the jointly generated action trajectory, while task-specific rewards preserve navigation performance. The same text-conditioned architecture is separately adapted to ground robots, UAVs, and autonomous vehicles. Across CityWalker, OpenFly, and nuScenes, NaviX-WAM achieves leading or competitive performance, including a $9.3^\circ$ scenario-mean MAOE on CityWalker. On OpenFly test-unseen, it improves success rate from $26.2\%$ to $64.3\%$ and SPL from $18.0\%$ to $52.4\%$ over the benchmark baseline. Ablations under factual and counterfactual settings show that the full model yields the lowest trajectory error, the highest directional agreement, and the strongest response to action interventions, confirming that the gains arise from reducing VACG rather than improving either modality in isolation.
\end{abstract}


\begin{figure}[t]
    \centering
    \includegraphics[width=0.95\columnwidth]
    {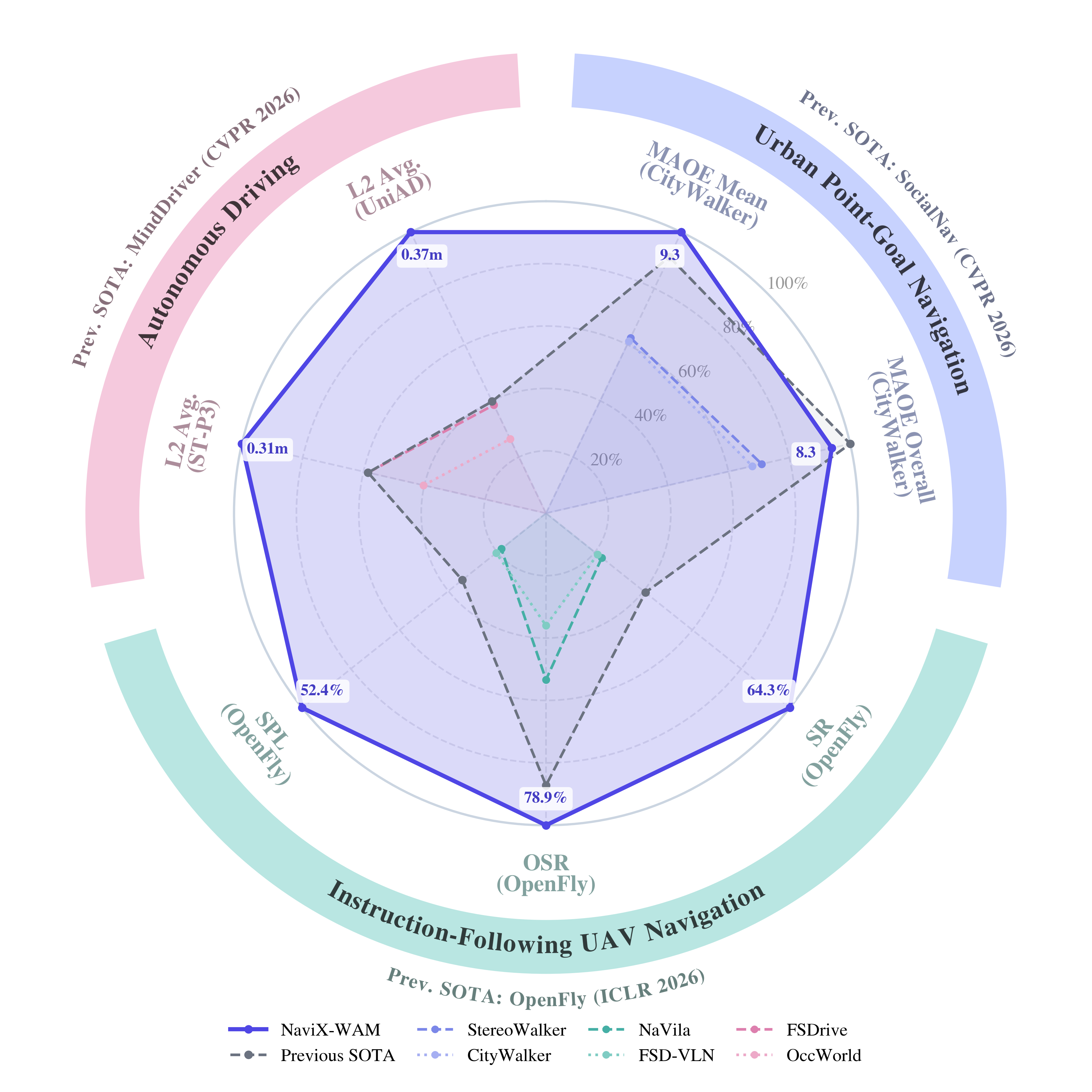}
    \caption{Cross-embodiment performance of NaviX-WAM.
    Comparison with metric-wise prior state of the art on CityWalker,
    OpenFly test-unseen, and nuScenes. Driving results use goal-conditioned NaviX-WAM\(^{\dagger}\).}
    \label{fig:cross_embodiment_performance}
\end{figure}

\section{Introduction}
Embodied navigation requires a model to reason about both \textbf{what action should be taken} and \textbf{how the world will change after that action} \cite{ding2026aboter,tian2026abotos, yang2026cenav,kong2026core}. Vision-language-action models (VLAs) mainly learn observation--action mappings, but action supervision does not explicitly describe the physical transition induced by an action \cite{chu2026abot0,gong2026abot1}. They may therefore capture effective behaviors without modeling the coupling among control, embodiment motion, and environmental evolution \cite{ye2026worldactionmodelszeroshot,yao2026discretewam}.

Visual world models connect prediction and control through either state-first generation with inverse dynamics or action-conditioned prediction of visual consequences
\cite{du2023learning,xie2025ldp,zhou2025dino_wm,assran2025vjepa2,bar2025nwm, xue2026omninav}. Recent consistency objectives further align predicted transitions with
externally specified or executed actions \cite{yan2026mwm,zhang2026deltajepa,seo2026acid,tseng2026sc3eval}.

World action models (WAMs) \cite{wang2026worldactionmodels} extend this paradigm by jointly generating future visual observations and actions. Recent WAMs~\cite{kim2026cosmospolicy,bi2026motus,motubrainteam2026motubrain,wang2026worldactionmodels,ye2026worldactionmodelszeroshot,ye2026gigaworldpolicy,li2026metis} demonstrate the potential of large-scale video priors and shared representations for embodied control. However, joint generation introduces a fundamental challenge: \textbf{joint generation does not guarantee joint consistency}. Since both modalities are generated by the model, a visually plausible future and a valid action sequence may still describe different physical transitions. Existing coupling mechanisms~\cite{kim2026cosmospolicy,ye2026worldactionmodelszeroshot,bi2026motus,motubrainteam2026motubrain,yao2026discretewam,li2025unifiedvideoactionmodel,li2026lingbot-va,ye2026gigaworldpolicy,li2026metis} based on shared latents, experts, masking, or generation orders improve interaction but do not explicitly enforce within-sample agreement. Ruan et al. \cite{ruan2026futurecompatible} further identify action--state compatibility as a reliability factor, but only use it for diagnosis and test-time selection.

We call this within-sample mismatch the \textbf{Visual--Action Consistency
Gap (VACG)}. Unlike action-conditioned consistency, VACG asks whether the
visual future and action sequence generated in the same sample represent one physical transition. We introduce \textbf{NaviX-WAM}, which addresses VACG through a unified interleaved representation, Transition-Consistent Anchor Conditioning (TCAC) during pre-training, and Visual--Action Intra-Sample Trajectory Alignment (VISTA) during reinforcement learning post-training. The same text-conditioned architecture is separately adapted to ground robots, UAVs, and autonomous vehicles.

Our main contributions are:
\begin{enumerate}
    \item We formulate the Visual--Action Consistency Gap (VACG), a fundamental limitation of action-generating WAMs where jointly generated visual futures and actions may correspond to different physical transitions.

    \item We introduce Transition-Consistent Anchor Conditioning (TCAC), which learns shared physical transitions through sparse visual and action anchors during pre-training.

    \item We propose Visual--Action Intra-Sample Trajectory Alignment (VISTA), a reinforcement-learning post-training framework that directly optimizes VACG in free joint visual--action generations.

    \item We develop a unified interleaved representation and text-conditioned navigation interface that enables a single architecture to support heterogeneous embodiments.
\end{enumerate}

\section{Related Work}
\textbf{Vision-Language-Action Architectures.} Vision-language-action models map observations and language directly to control, using autoregressive tokens or continuous action generation \cite{kim2025openvla,black2026pi0,xiang2025navr2}. Their primary objective, $p(\mathbf A\mid\mathbf O,\ell)$, predicts what to do without explicitly modeling the visual consequence of the same action \cite{gong2026poinav,yang2026asyncshield,chen2026explore}.

\textbf{World Models and World Action Model Architectures.} Visual world models either decode actions from predicted futures or predict consequences under candidate actions \cite{du2023learning,xie2025ldp,zhou2025dino_wm,assran2025vjepa2,bar2025nwm,chen2025astranav}. WAMs instead generate future observations and actions in one system \cite{wang2026worldactionmodels}. Existing designs couple them through shared latents, experts, masking, or directional generation \cite{kim2026cosmospolicy,ye2026worldactionmodelszeroshot,motubrainteam2026motubrain,yao2026discretewam,li2025unifiedvideoactionmodel,li2026lingbot-va,ye2026gigaworldpolicy,li2026metis,liu2026navforesee}. These mechanisms promote interaction, but do not directly require the two outputs in each sample to represent the same transition.

\textbf{Consistency Learning and Generative Post-Training.}
Recent work improves action-conditioned rollout consistency,
action-sensitive representations, and candidate realizability
\cite{yan2026mwm,zhang2026deltajepa,seo2026acid,tseng2026sc3eval}.
Ruan et al.~\cite{ruan2026futurecompatible} use action--state consistency for diagnosis and test-time selection. NaviX-WAM instead learns within-sample agreement through TCAC during pre-training and VISTA during post-training, using group-based optimization for nondifferentiable rewards
\cite{black2024training,shao2024deepseekmath_grpo}. Additional discussion is provided in the supplementary material.

\section{Problem Formulation: The Visual--Action Consistency Gap}

\subsection{Joint Visual and Action Generation}

Given context \(c\), an action-generating WAM jointly samples
\begin{equation}
(\hat{\mathbf V},\hat{\mathbf A})
\sim p_\theta(\mathbf V,\mathbf A\mid c),
\end{equation}
where \(c\) may contain observations, language instructions, goals, and
embodiment states. By contrast, an action-conditioned world model receives an
external action sequence \(\mathbf A^{\mathrm{ext}}\) and predicts
\begin{equation}
\hat{\mathbf V}
\sim q_\theta(\mathbf V\mid c,\mathbf A^{\mathrm{ext}}).
\end{equation}
Thus, WAMs must ensure agreement between two freely generated outputs, whereas action-conditioned models evaluate whether a visual transition realizes a fixed action. This distinction is independent of the underlying architecture and modality representation.

\subsection{Visual--Action Consistency Gap}

Visual and action sequences are heterogeneous and cannot be directly compared. We therefore map them into a shared transition space $\mathcal T$:
\begin{equation}
\hat{\tau}^{v}=\Phi_v(c,\hat{\mathbf V}),
\qquad
\hat{\tau}^{a}=\Phi_a(c,\hat{\mathbf A}),
\qquad
\hat{\tau}^{v},\hat{\tau}^{a}\in\mathcal T .
\end{equation}
Here, $\Phi_v$ extracts the transition implied by the generated visual future, while $\Phi_a$ derives the transition induced by the generated actions. Given a transition distance $d_{\mathcal T}$, we define the Visual--Action Consistency Gap (VACG) as
\begin{equation}
\Delta_{\mathrm{VACG}}(\theta)=
\mathbb{E}_{c\sim\mathcal D,
(\hat{\mathbf V},\hat{\mathbf A})\sim p_\theta(\cdot|c)}
\left[
d_{\mathcal T}
\left(
\Phi_v(c,\hat{\mathbf V}),
\Phi_a(c,\hat{\mathbf A})
\right)
\right].
\end{equation}

Standard WAM training typically optimizes the two modalities independently:
\begin{equation}
\mathcal L_{\mathrm{marginal}}
=
\mathcal L_v(\hat{\mathbf V},\mathbf V^*)
+
\mathcal L_a(\hat{\mathbf A},\mathbf A^*).
\end{equation}
Low marginal errors do not imply a low VACG, because individually plausible visual futures and actions may still represent different transitions. VACG therefore measures within-sample visual--action agreement independently of a specific architecture or representation. When
\(\mathbf A=\mathbf A^{\mathrm{ext}}\), it reduces to external-action
realizability in an action-conditioned world model.

\subsection{Consistency Under Modality Intervention and Task Correctness}

Low VACG under free joint sampling does not necessarily imply that both modalities share a common transition representation, as the model may exploit separate marginal correlations. We therefore evaluate consistency under modality intervention, where part of either modality is fixed and the remaining sequence is conditionally generated. Let $M_v$ and $M_a$ denote anchor positions in the visual and action sequences, with complements $\bar M_v$ and $\bar M_a$. Given anchors $\mathbf V^{\mathrm{anc}}_{M_v}$ and $\mathbf A^{\mathrm{anc}}_{M_a}$, the model completes the remaining positions:
\begin{equation}
(\hat{\mathbf V}_{\bar M_v},\hat{\mathbf A}_{\bar M_a})
\sim
p_\theta\!\left(
\mathbf V_{\bar M_v},\mathbf A_{\bar M_a}
\mid
\mathbf V^{\mathrm{anc}}_{M_v},
\mathbf A^{\mathrm{anc}}_{M_a},
c
\right).
\end{equation}

Let $\tilde{\mathbf V}$ and $\tilde{\mathbf A}$ denote the completed sequences after combining anchors and generated values. A transition-consistent completion should satisfy:
\begin{equation}
\Phi_v(c,\tilde{\mathbf V})
\simeq
\Phi_a(c,\tilde{\mathbf A}).
\end{equation}

This intervention only refers to conditional generation with fixed model inputs and does not imply causal identification. Moreover, consistency alone does not guarantee task success: a static visual sequence paired with zero actions may be internally consistent but fail the navigation objective. Therefore, VACG optimization should be combined with task-oriented supervision, rewards, or safety constraints.

\section{Method}

\begin{figure*}[t]
    \centering
    \includegraphics[width=0.9\textwidth]{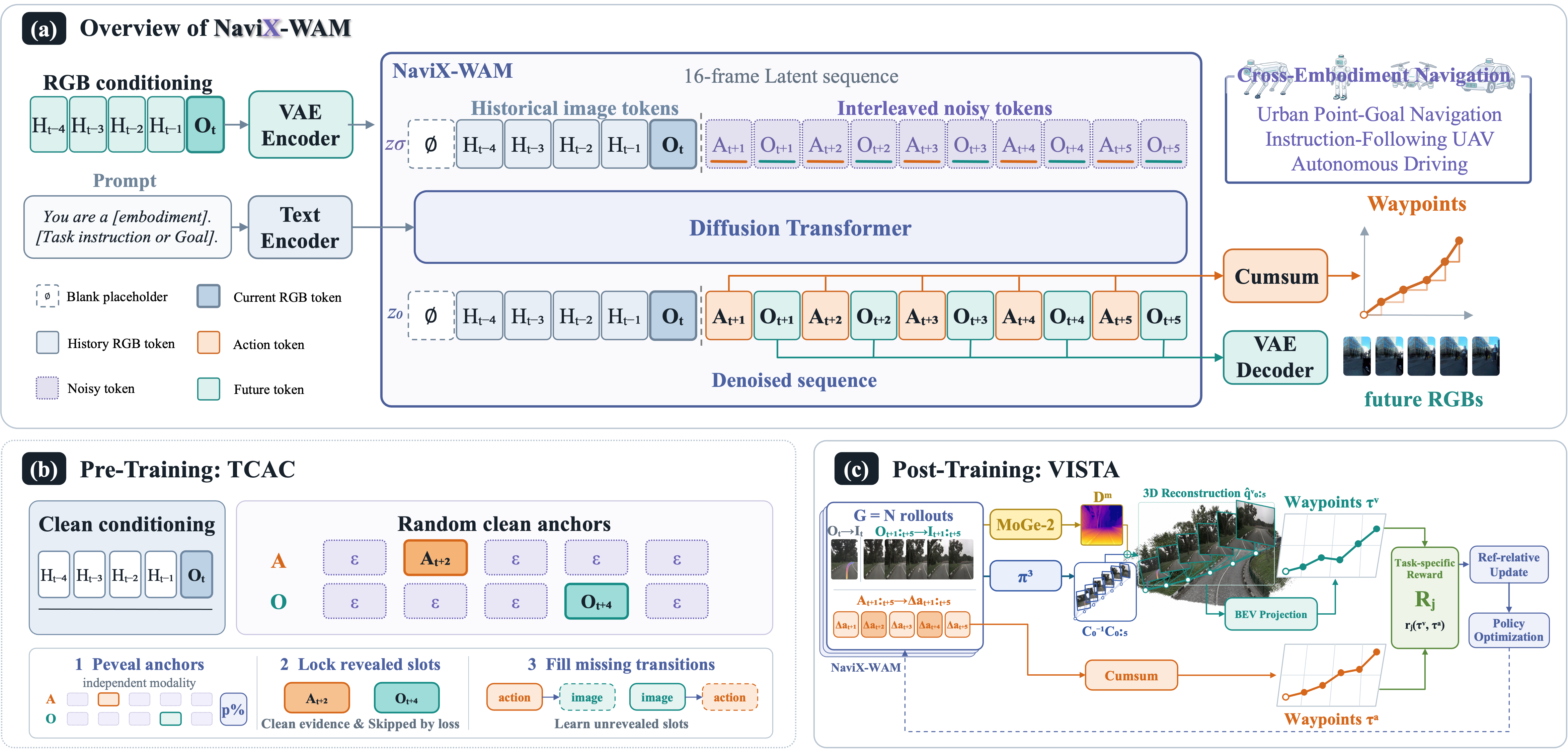}
    \caption{
    \textbf{Overview of NaviX-WAM.}
    (a) A unified interleaved latent representation jointly models visual observations and actions within the same diffusion process.
    (b) TCAC introduces sparse visual and action anchors during pre-training to learn shared physical transitions.
    (c) VISTA aligns trajectories recovered from generated videos with generated actions during post-training.
    }
    \label{fig:overview}
\end{figure*}

\subsection{Overview}

As shown in Figure~\ref{fig:overview}, NaviX-WAM initializes a Cosmos-Predict2 backbone
\cite{nvidia2026cosmospredict} and represents future observations and actions in one interleaved diffusion sequence. TCAC learns cross-modal transition coupling during pre-training, whereas VISTA optimizes the consistency of anchor-free joint rollouts during post-training. A shared text-conditioned interface specifies the task and embodiment without changing the architecture.

\subsection{Unified Interleaved Latent Representation and Text-Conditioned Navigation Interface}
Following the latent-frame injection principle of Cosmos Policy
\cite{kim2026cosmospolicy}, NaviX-WAM writes normalized waypoint actions into latent frames with the same structure as visual latents, avoiding a separate action head. Because the Wan2.1 VAE compresses time by a factor of four, each semantic action step is repeated four times in pixel space to align with one temporal latent frame; the same diffusion Transformer then processes both modalities.

The 2B-parameter backbone uses three-dimensional RoPE, T5 conditioning, and a Wan2.1 spatiotemporal VAE. Its 16-frame sequence contains one empty frame, four historical observations, the current observation, and five interleaved future pairs:
\begin{equation}
[A_{t+1},O_{t+1},\ldots,A_{t+5},O_{t+5}].
\end{equation}
Placing each action adjacent to its corresponding visual consequence promotes local cross-modal interaction, while condition and loss masks specify observed and predicted frames under the EDM objective \cite{karras2022elucidating}.

Embodiment and task are specified by the shared template \texttt{You are a [embodiment]. [task instruction or goal].}; the architecture and latent layout remain unchanged across benchmarks.

\subsection{TCAC for Navigation Pre-Training}
TCAC encourages NaviX-WAM to infer visual and action trajectories as two
manifestations of the same physical transition. During navigation
pre-training, it independently reveals sparse clean visual and action anchors in the interleaved future sequence and requires the model to reconstruct the remaining noised latents. Unlike standard diffusion training, in which all future latents are jointly corrupted, this conditional completion forces each modality to exploit evidence from the other while preserving temporal continuity.

Let $\mathcal K_o$ and $\mathcal K_a$ denote the index sets of future visual and action latent frames, respectively. For each modality $m\in\{o,a\}$ and every frame $k\in\mathcal K_m$, we independently sample $M^m_k\sim\mathrm{Bernoulli}(p_m)$. For each $m\in\{o,a\}$ and $k\in\mathcal K_m$, let $z^m_{\sigma,k}$ and $z^m_{0,k}$ denote the noised latent and its clean ground-truth value. When $M^m_k=1$, that latent frame is replaced by $z^m_{0,k}$:
\begin{equation}
\tilde z^m_{\sigma,k}
=(1-M^m_k)z^m_{\sigma,k}+M^m_k z^m_{0,k},
\quad m\in\{o,a\}.
\end{equation}

This frame-wise sampling produces arbitrary subsets of visual and action anchors. Aligned visual and action frames may both be revealed when their independent samples equal 1. Combined with task-level condition and loss masks, these local patterns support four behaviors within one model: free joint generation used as the policy output, a world-model mode that predicts future observations from given actions, an inverse-dynamics mode that recovers actions from given visual transitions, and mixed completion from partial visual–action evidence. These behaviors arise from different conditioning patterns rather than separate branches.

The main denoising loss is computed only at unforced positions. The anchors are visual and action observations of the same physical process, so completing the remaining sequence requires both cross-modal agreement and temporal continuity. The pre-training objective is
\begin{equation}
\mathcal L_{\mathrm{pre}}
=
\lambda_o\mathcal L_{\mathrm{diff}}^o
+
\lambda_a\mathcal L_{\mathrm{diff}}^a
+
\lambda_v\mathcal L_{\mathrm{value}} .
\end{equation}

Thus, TCAC transforms standard joint generation into transition-consistent conditional completion, directly addressing the source of VACG during pre-training.

\subsection{VISTA for Post-Training}
TCAC constrains anchored completions but does not directly optimize
anchor-free joint sampling. VISTA therefore samples freely generated
visual--action rollouts:
\begin{equation}
\{(\hat{\mathbf V}_i,\hat{\mathbf A}_i)\}_{i=1}^{G}
\sim p_{\theta}(\mathbf V,\mathbf A\mid c).
\end{equation}
For each rollout, generated action increments define the action trajectory,
while ego-motion recovered from the generated video defines the visual
trajectory. Unlike TCAC, no visual or action anchors are provided during this stage. VISTA instead evaluates whether the generated visual sequence and action sequence describe the same underlying transition.

\textbf{Recovering Visual Trajectories from Generated Videos.}
The generated action sequence directly provides predicted waypoint increments. 

To obtain the corresponding visual trajectory, VISTA decodes generated visual latents into future frames and estimates camera motion using frozen $\pi^3$ \cite{wang2026pi3} and MoGe-2 \cite{wang2026moge}. Specifically, $\pi^3$ predicts camera poses and relative transformations:
\begin{equation}
\mathbf T_k^{(0)}=C_0^{-1}C_k,
\end{equation}
where $C_k\in SE(3)$ denotes the camera-to-world transformation of frame $k$.

The resulting translation is defined up to an unknown scale. We therefore recover metric scale using MoGe-2 depth and point maps. Given the scale-ambiguous point map $P_k^{\pi^3}$ and metric point map $P_k^m$, the scale factor is estimated by:
\begin{equation}
s_k=
\sqrt{
\frac{
\sum_n\|P_{k,n}^{m}-\bar P_k^{m}\|_2^2}
{
\sum_n\|P_{k,n}^{\pi^3}-\bar P_k^{\pi^3}\|_2^2}
},
\qquad
s=\operatorname{median}_k(s_k).
\end{equation}

The recovered camera translations are converted into metric positions as
$\hat{\mathbf q}^{v}_k=s\mathbf t_k$ and projected into the navigation plane to obtain visual waypoints $\hat{\mathbf p}^{v}_k=\mathcal P(\hat{\mathbf q}^{v}_k)$.

The corresponding visual displacement trajectory is then:
\begin{equation}
\Delta \mathbf v_k=
\hat{\mathbf p}^{v}_k-\hat{\mathbf p}^{v}_{k-1}.
\end{equation}

\textbf{Visual--Action Trajectory Alignment.}
After recovering the visual trajectory, VISTA compares it with the generated action trajectory in the shared transition space defined by VACG. The alignment objective evaluates whether the two trajectories agree in both directional evolution and geometric structure.

Specifically, VISTA measures the consistency between:
\begin{equation}
\tau^v=
\{\hat{\mathbf p}^{v}_0,\ldots,\hat{\mathbf p}^{v}_K\},
\qquad
\tau^a=
\{\hat{\mathbf p}^{a}_0,\ldots,\hat{\mathbf p}^{a}_K\},
\end{equation}
where $\tau^a$ is obtained by accumulating generated action increments.

This trajectory-level comparison provides a direct signal for reducing VACG after removing training-time anchors. Compared with pixel reconstruction or action imitation objectives, VISTA evaluates whether the generated modalities correspond to the same physical transition.

\begin{table*}[t]
    \centering
    \caption{\textbf{Open-Loop Evaluation on CityWalker Benchmark}. We evaluate MAOE metric in each critical scenario. Percentages under scenarios indicate their data proportions. The "Mean" column shows scenario means averaged over six scenarios; "All" shows sample means over all data samples. $^{*}$ indicates zero-shot inference.}
    \label{tab:benchmark}
    \begin{tabular}{l|c|cccccc|c}
    \toprule

        \multirow{2}{*}{\textbf{Method}} & \multirow{2}{*}{\textbf{Mean}} & \textbf{Turn} & \textbf{Crossing} & \textbf{Detour} & \textbf{Proximity} & \textbf{Crowd} & \textbf{Other} & \textbf{All} \\ 

        & & 8\% & 12\% & 12\% & 6\% & 7\% & 55\% & 100\% \\ 
        \midrule
        GNM~\cite{shah2023gnm}
         & 16.2 & 31.1 & 14.8 & 12.5 & 14.7 & 12.8 & 11.0 & 12.1\\

        ViNT~\cite{shah2023vint}
         & 16.5 & 31.1 & 15.4 & 12.9 & 14.8 & 13.3 & 11.6 & 12.6\\

        NoMaD~\cite{sridhar2024nomad}
         & 19.1 & 35.1 & 18.5 & 15.6 & 18.1 & 14.3 & 12.8 & 12.1\\

        CityWalker$^{*}$~\cite{liu2025citywalker}
         & 16.5 & 26.8 & 15.5 & 16.3 & 16.3 & 13.1 & 11.3 & 12.7\\

        CityWalker~\cite{liu2025citywalker}
         & 15.2 & 26.6 & 14.1 & 13.9 & 14.3 & 12.0 & 10.4 & 11.5\\

        StereoWalker$^{*}$~\cite{zhou2025empoweringdynamicurbannavigation}
         & 15.8 & 26.1 & 14.8 & 17.0 & 14.4 & 12.2 & 10.2 & 11.7\\
         
        StereoWalker~\cite{zhou2025empoweringdynamicurbannavigation}
         & 14.9 & 28.1 & 13.5 & 13.0 & 14.0 & 11.2 & 9.8 & 11.0\\
         
        SocialNav~\cite{chen2026socialnav}
         &  10.2 & \underline{20.1} &  \underline{8.8}  &  \underline{8.4} &  \textbf{8.9} &  \underline{7.6} &  \textbf{7.2} &  \textbf{7.8}\\ 

        \midrule
         

        \textbf{NaviX-WAM}
         &  \textbf{9.3} & \textbf{15.4} &  \textbf{8.6}  &  \textbf{7.9} &  \underline{9.1} &  \textbf{7.3} &  \underline{7.4} &  \underline{8.3}\\ 
        \textbf{NaviX-WAM}$^\dagger$
         &  11.1 & 15.5 &  9.7  &  \textbf{7.9} &  \underline{9.1} &  \textbf{9.3} &  \underline{7.9} &  8.7\\ 
    \bottomrule
    \end{tabular}
\end{table*}

\textbf{Embodiment-Specific Task Optimization.}
Visual--action alignment alone does not guarantee task completion. For example, a stationary trajectory may achieve low visual--action discrepancy while failing navigation objectives. Therefore, VISTA combines VACG-based alignment with embodiment-specific task rewards.

The reward is constructed modularly across embodiments. All tasks share visual--action consistency and expert trajectory similarity objectives, while additional embodiment-specific rewards are combined according to each navigation setting. Further details of the reward design and corresponding ablation studies are provided in the appendix.

Finally, the optimized reward is used to update the diffusion WAM in latent space. We adopt group-based policy optimization with a reference-model regularization strategy to stabilize generative model updates, following recent reinforcement-learning approaches for generative models \cite{black2024training,shao2024deepseekmath_grpo}. The optimization procedure serves only as the training mechanism; the central contribution of VISTA is the VACG-driven visual--action trajectory alignment objective.

\begin{table*}[t]
\centering
\caption{\textbf{Close-Loop Evaluation on Openfly Benchmark.}. We
bold the best results and underline the second best results.}
\label{tab:results}
\begin{tabular}{l|cccc|cccc}
\toprule
\multirow{2}{*}{Method} & \multicolumn{4}{c}{test-seen} & \multicolumn{4}{c}{test-unseen}\\ 
\cmidrule(lr){2-5} \cmidrule(lr){6-9} 
& NE$\downarrow$ & SR$\uparrow$ & OSR$\uparrow$ & SPL$\uparrow$
& NE$\downarrow$ & SR$\uparrow$ & OSR$\uparrow$ & SPL$\uparrow$ \\ \midrule 
Seq2Seq~\cite{krantz2020beyond}
& 205m & 2.9\% & 24.3\% & 2.6\%
& 229m & 2.1\% & 20.6\% & 1.1\% \\

CMA~\cite{krantz2020beyond}
& 161m & 5.4\% & 28.1\% & 4.8\%
& 217m & 4.6\% & 24.4\% & 2.1\% \\

See-Point-Fly~\cite{hu2025see}
& -- & -- & -- & --
& 191m & 8.2\% & 12.7\% & 6.3\% \\

AerialVLN~\cite{liu2023aerialvln}
& 139m & 7.5\% & 30.0\% & 6.8\%
& 214m & 7.3\% & 28.1\% & 4.4\% \\

Navid~\cite{zhang2024navid}
& 153m & 13.0\% & 38.2\% & 11.6\%
& 210m & 10.8\% & 27.2\% & 5.0\% \\

NaVila~\cite{cheng2025navila}
& 132m & 20.3\%
& 53.5\% & 17.8\%
& 202m & 14.7\%
& 42.1\% & 9.6\% \\

FSD-VLN~\cite{zhu2026fsdvln}
& \textbf{76m} & 26.7\% & 43.3\% & \underline{22.8\%}
& \textbf{78m} & 13.6\% & 28.4\% & 10.7\% \\

OpenFly~\cite{gao2026openfly}
& \underline{118.7} & \underline{28.8\%} & \underline{63.1\%} & 18.7\%
& 164.4m & \underline{26.2\%} & \underline{68.8\%} & \underline{18.0\%} \\

\midrule

\textbf{NaviX-WAM}
& 141.9m & \textbf{40.0\%} & \textbf{71.3\%} & \textbf{30.6\%}
& \underline{83.8m} & \textbf{64.3\%} & \textbf{78.9\%} & \textbf{52.4\%} \\
\bottomrule
\end{tabular}
\end{table*}

\begin{table*}[t]
    \centering
    \caption{\textbf{Open-loop trajectory planning on
    nuScenes under the ST-P3 and UniAD protocols.} * indicates that the ego status is additionally used. $\dagger$ denotes training with a goal point as the task condition. The unmarked NaviX-WAM strictly follows the benchmark setup. Best and second-best results among methods excluding NaviX-WAM$^\dagger$
    are shown in bold and underlined, respectively.}
    \label{tab:nuscenes_planning}

    \begingroup
    \setlength{\tabcolsep}{2.0pt}
    \renewcommand{\arraystretch}{1.08}

    \resizebox{\textwidth}{!}{%
    \begin{tabular}{@{}l|cccccccc|cccccccc|l@{}}
        \toprule
        \multirow{3}{*}{\textbf{Method}}
        & \multicolumn{8}{c}{\textbf{ST-P3 protocol}}
        & \multicolumn{8}{c}{\textbf{UniAD protocol}}
        & \multirow{3}{*}{\textbf{Backbone}} \\
        \cmidrule(lr){2-9}
        \cmidrule(lr){10-17}

        & \multicolumn{4}{c}{\textbf{L2 (m)} $\downarrow$}
        & \multicolumn{4}{c}{\textbf{Collision (\%)} $\downarrow$}
        & \multicolumn{4}{c}{\textbf{L2 (m)} $\downarrow$}
        & \multicolumn{4}{c}{\textbf{Collision (\%)} $\downarrow$}
        & \\

        \cmidrule(lr){2-5}
        \cmidrule(lr){6-9}
        \cmidrule(lr){10-13}
        \cmidrule(lr){14-17}

        & 1s & 2s & 3s & Avg.
        & 1s & 2s & 3s & Avg.
        & 1s & 2s & 3s & Avg.
        & 1s & 2s & 3s & Avg.
        & \\
        \midrule

        UniAD~\cite{hu2023planning}
        & -- & -- & -- & --
        & -- & -- & -- & --
        & 0.59 & 1.01 & \underline{1.48} & 1.03
        & 0.16 & 0.51 & 1.64 & 0.77
        & -- \\

        VAD~\cite{jiang2023vad}
        & 0.69 & 1.22 & 1.83 & 1.25
        & \underline{0.06} & 0.68 & 2.52 & 1.09
        & -- & -- & -- & --
        & -- & -- & -- & --
        & -- \\

        \addlinespace[2pt]

        ELM~\cite{zhou2024embodied}
        & -- & -- & -- & --
        & -- & -- & -- & --
        & \textbf{0.34} & 1.23 & 2.57 & 1.38
        & 0.12 & 0.50 & 2.36 & 0.99
        & BLIP-2.7B \\

        OccWorld~\cite{zheng2024occworld}
        & 0.39 & 0.73 & 1.18 & 0.77
        & 0.11 & 0.19 & 0.67 & 0.32
        & 0.52 & 1.27 & 2.41 & 1.40
        & 0.12 & 0.40 & 2.08 & 0.87
        & GPT-3-like \\

        \addlinespace[2pt]

        PreWorld~\cite{li2025semi}
        & -- & -- & -- & --
        & -- & -- & -- & --
        & 0.49 & 1.22 & 2.32 & 1.34
        & 0.19 & 0.57 & 2.65 & 1.14
        & -- \\

        OmniDrive~\cite{wang2025omnidrive}
        & 0.40 & 0.80 & 1.32 & 0.84
        & \textbf{0.04} & 0.46 & 2.32 & 0.94
        & -- & -- & -- & --
        & -- & -- & -- & --
        & LLaVA-7B \\

        FSDrive~\cite{zeng2026futuresightdrive}
        & \underline{0.28} & \underline{0.52} & \underline{0.80} & \textbf{0.53}
        & \underline{0.06} & \underline{0.13} & \underline{0.32} & \textbf{0.17}
        & 0.40 & \underline{0.89} & 1.60 & 0.96
        & 0.07 & \textbf{0.12} & 1.02 & 0.40
        & Qwen2-VL-2B \\

        \addlinespace[2pt]

        MindDriver~\cite{zhang2026minddriver}
        & \textbf{0.27} & \textbf{0.51} & 0.82 & \textbf{0.53}
        & \underline{0.06} & \textbf{0.12} & \underline{0.32} & \textbf{0.17}
        & \underline{0.35} & \textbf{0.87} & 1.57 & \underline{0.93}
        & \underline{0.04} & 0.19 & \underline{0.91} & \underline{0.38}
        & Qwen2.5-VL-3B \\

        \midrule

        \textbf{NaviX-WAM}$^\dagger$
        & 0.25 & 0.32 & 0.35 & 0.31
        & 0.01 & 0.02 & 0.12 & 0.05
        & 0.30 & 0.41 & 0.40 & 0.37
        & 0.03 & 0.15 & 0.46 & 0.22
        & \multirow{2}{*}{Cosmos-Predict2-2B} \\

        \textbf{NaviX-WAM}
        & 0.38 & 0.59 & \textbf{0.76} & \underline{0.58}
        & 0.18 & 0.19 & \textbf{0.30} & \underline{0.22}
        & 0.50 & \textbf{0.87} & \textbf{1.12} & \textbf{0.83}
        & \textbf{0.03} & \underline{0.15} & \textbf{0.84} & \textbf{0.34}
        & \\

        \bottomrule
    \end{tabular}%
    }
    \endgroup
\end{table*}

\section{Experiments}
\subsection{Experimental Setup}
\paragraph{Datasets.}
All samples are converted to a common format containing historical
observations, future visual frames, waypoint trajectories, text conditions,
goals, and embodiment metadata. Embodiment-specific adaptation uses CityWalker for urban point-goal
navigation, OpenFly~\cite{gao2026openfly} for instruction-following UAV
navigation, and nuScenes~\cite{caesar2020nuscenes} for autonomous driving.
During VISTA post-training, generated rollouts are paired with expert
trajectories as task references; quadruped adaptation additionally uses the released CityWalker teleoperation data. Dataset statistics and preprocessing details are provided in the supplementary material.

\paragraph{Implementation details.}
We initialize the 2B-parameter NaviX-WAM backbone from Cosmos-Predict2~\cite{nvidia2026cosmospredict}. For TCAC, visual and action anchors are sampled independently with \(p_o=p_a=0.05\) at each future latent slot, and training is conducted on 384 NVIDIA H20 GPUs. For VISTA, we sample eight free rollouts per condition and perform latent-space post-training with reference-model regularization on 128 NVIDIA H20 GPUs. Further optimization settings and configurations are provided in the appendix.

\subsection{Metrics}

\label{sec:metrics}

\paragraph{Urban Point-Goal Navigation.}
We evaluate quadruped navigation on the CityWalker benchmark~\cite{liu2025citywalker} using Maximum Average Orientation Error (MAOE), which measures the worst-case angular deviation between predicted and expert waypoint directions over the prediction horizon. Lower values indicate better trajectory alignment.

\paragraph{Instruction-Following UAV Navigation.}
We evaluate language-guided UAV navigation on the OpenFly benchmark~\cite{gao2026openfly} using the official seen and unseen splits. We report Navigation Error (NE), Success Rate (SR), Oracle Success Rate (OSR), and Success weighted by Path Length (SPL), following the benchmark protocol.

\paragraph{Autonomous Driving.}
We evaluate end-to-end trajectory planning on nuScenes~\cite{caesar2020nuscenes} under the ST-P3~\cite{hu2022st} and UniAD~\cite{hu2023planning} evaluation protocols. We report trajectory displacement error (L2) and collision rate using their respective official evaluators. Since NaviX-WAM predicts five future visual observations and waypoint actions, evaluation follows the standard benchmark setting and uses only the first three future steps.

\paragraph{Visual--Action Consistency.}
We report Visual--Action Trajectory Error (VATE), the centered,
scale-normalized, and optimally rotated shape residual between cumulative
visual and action trajectories, and Visual--Action Directional Agreement
(VADA), the mean cosine similarity between corresponding segment headings.
Zero-length segments are assigned heading \(0\), yielding
\(\mathrm{VADA}\in[-1,1]\).

For counterfactual evaluation, we inject left-to-right lateral trajectories
into the same scene and reuse the initial diffusion noise across interventions.
VATE and VADA then measure whether the recovered visual motion follows the
injected action in shape and direction.


\subsection{Comparison with State-of-the-arts}

\paragraph{Urban point-goal navigation.}
As shown in Table~\ref{tab:benchmark}, NaviX-WAM achieves the lowest
scenario-mean MAOE of \(9.3^\circ\), improving upon SocialNav's
\(10.2^\circ\) by \(8.8\%\), while using less than half of its training data.
This result highlights NaviX-WAM's data efficiency in urban waypoint prediction.

\paragraph{Instruction-Following UAV Navigation.}
Table~\ref{tab:results} shows that NaviX-WAM achieves the best SR, OSR, and
SPL on both OpenFly splits. On test-seen, it improves the strongest prior
results by \(11.2\), \(8.2\), and \(7.8\) percentage points, respectively.
The advantage is more pronounced on test-unseen, where NaviX-WAM reaches
\(64.3\%\) SR, \(78.9\%\) OSR, and \(52.4\%\) SPL, exceeding the previous
best results by \(38.1\), \(10.1\), and \(34.4\) points. It also obtains the
second-lowest unseen NE of \(83.8\,\mathrm{m}\), close to the
\(78\,\mathrm{m}\) of FSD-VLN. The substantial gains on the unseen split
indicate strong generalization in closed-loop language-conditioned navigation.

\begin{figure*}[!ht]
    \centering
    \includegraphics[width=0.85\linewidth]
    {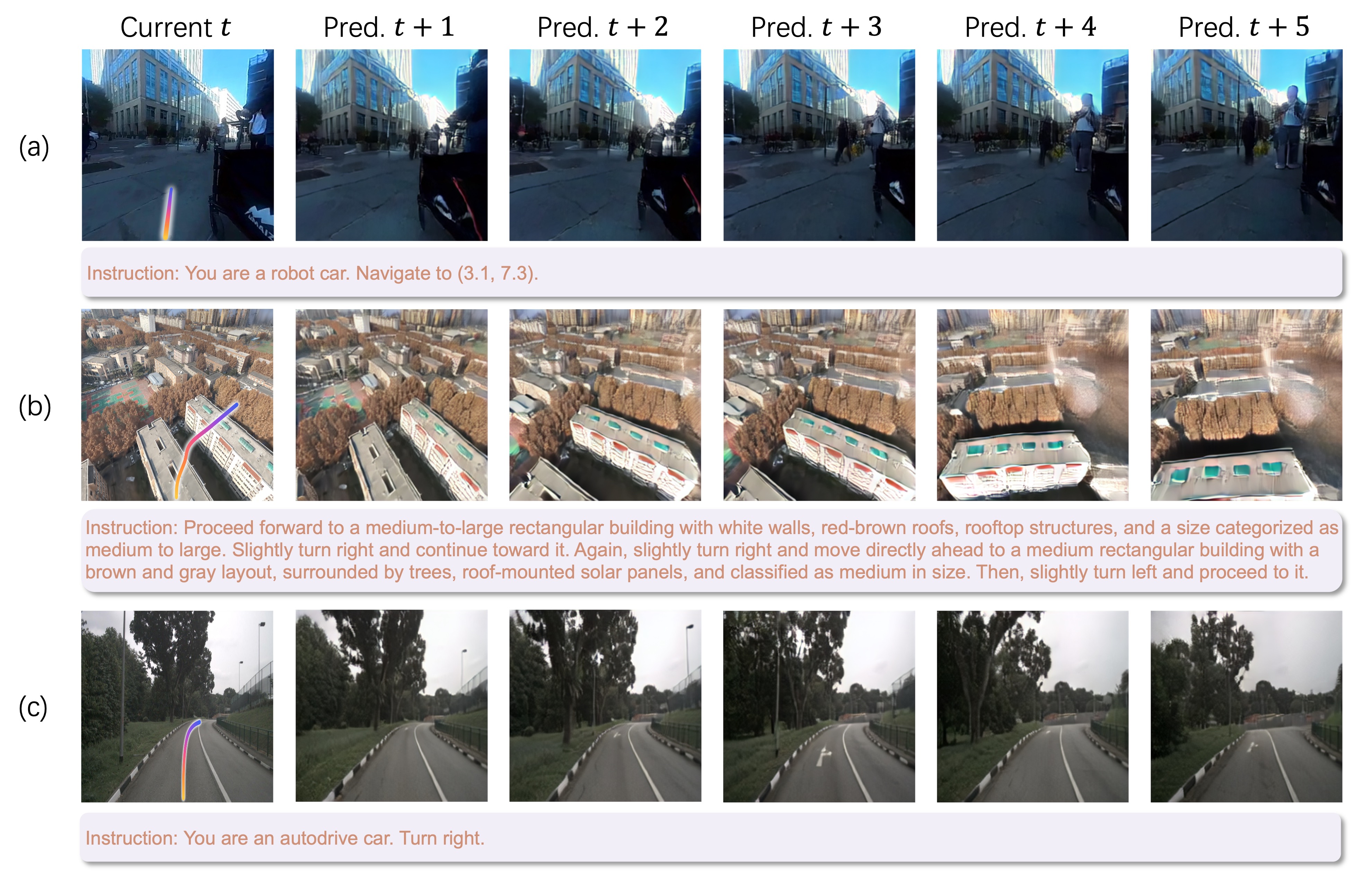}
    \caption{\textbf{Visualizations of Actions and Images Across Embodiments and Tasks.} In each row, the first panel shows the current observation with the predicted trajectory, followed by generated future frames conditioned on the corresponding instruction.}
    \label{fig:vis}
\end{figure*}

\paragraph{Autonomous Driving.}

Under the benchmark-matched setting in Table~\ref{tab:nuscenes_planning},
NaviX-WAM obtains the second-best average L2 error and collision rate under
the ST-P3 protocol, reaching \(0.58\,\mathrm{m}\) and \(0.22\%\),
respectively, while achieving the best 3-second results of
\(0.76\,\mathrm{m}\) and \(0.30\%\). Under the UniAD protocol, it establishes
the best average L2 error of \(0.83\,\mathrm{m}\) and collision rate of
\(0.34\%\), improving the previous best results by \(10.8\%\) and
\(10.5\%\), respectively. With additional goal-point conditioning,
NaviX-WAM$^\dagger$ further reduces the average L2 error and collision rate
to \(0.31\,\mathrm{m}/0.05\%\) under ST-P3 and
\(0.37\,\mathrm{m}/0.22\%\) under UniAD. Since this variant uses additional
task information, it is reported separately from the like-for-like
state-of-the-art comparison.


\subsection{Ablation Study}

We ablate Transition-Consistent Anchor Conditioning (TCAC) and Visual--Action Intra-Sample Trajectory Alignment (VISTA) on CityWalker. All variants use the same backbone and interleaved visual--action representation. We evaluate navigation accuracy using MAOE and within-sample consistency using VATE and VADA under factual and counterfactual (CF) generation.

\begin{table}[t]
    \centering
    \caption{
    Ablation study of TCAC and VISTA on the CityWalker benchmark.
    MAOE evaluates navigation accuracy, while VATE and VADA measure visual--action consistency under factual and counterfactual settings.
    }
    \label{tab:ablation}
    \small
    \setlength{\tabcolsep}{1.6pt}
    \begin{tabular}{cc|cc|cccc}
        \toprule
        TCAC & VISTA
        & Mean$\downarrow$
        & All$\downarrow$
        & \multicolumn{2}{c|}{VATE$\downarrow$}
        & \multicolumn{2}{c}{VADA$\uparrow$}
        \\
        \cmidrule(lr){5-6}
        \cmidrule(lr){7-8}
        &
        &
        &
        &
        Fact.
        & CF
        & Fact.
        & CF
        \\
        \midrule

        $\times$ & $\times$
        & 14.7 & 12.9
        & 0.223 & 0.233
        & 0.613 & 0.480
        \\

        \checkmark & $\times$
        & 11.1 & 10.4
        & 0.107 & 0.117
        & 0.908 & 0.715
        \\

        $\times$ & \checkmark
        & 9.6 & 9.2
        & 0.072 & 0.105
        & 0.881 & 0.700
        \\

        \checkmark & \checkmark
        & \textbf{9.3} & \textbf{8.3}
        & \textbf{0.070} & \textbf{0.092}
        & \textbf{0.945} & \textbf{0.721}
        \\
        \bottomrule
    \end{tabular}
\end{table}

\begin{table}[ht]
    \centering
    \caption{
    Cross-evaluator counterfactual consistency ablation. Good (\%) is the proportion rated Good by Qwen3.7-Max or human evaluators; VATE and VADA are computed with MapAnything. Best results are bolded.
    }
    \label{tab:independent_ablation}
    \small
    \setlength{\tabcolsep}{1.6pt}
    \begin{tabular}{@{}cc|cc|cc|cc@{}}
        \toprule
        TCAC & VISTA
        & \multicolumn{2}{c|}{Good (\%)$\uparrow$}
        & \multicolumn{2}{c|}{VATE$\downarrow$}
        & \multicolumn{2}{c}{VADA$\uparrow$}
        \\
        \cmidrule(lr){3-4}
        \cmidrule(lr){5-6}
        \cmidrule(lr){7-8}
        &
        &
        Qwen
        & Human
        & Fact.
        & CF
        & Fact.
        & CF
        \\
        \midrule

        $\times$ & $\times$
        & 58.0 & 20.0
        & 0.192 & 0.217
        & 0.763 & 0.501
        \\

        \checkmark & $\times$
        & 62.0 & 26.7
        & 0.120 & 0.161
        & 0.930 & 0.617
        \\

        $\times$ & \checkmark
        & 67.0 & 40.0
        & \textbf{0.088} & 0.153
        & 0.842 & 0.569
        \\

        \checkmark & \checkmark
        & \textbf{79.0} & \textbf{46.7}
        & 0.108 & \textbf{0.130}
        & \textbf{0.943} & \textbf{0.619}
        \\
        \bottomrule
    \end{tabular}
\end{table}

\paragraph{Component Contributions.}
Table~\ref{tab:ablation} shows that both components improve navigation and
visual--action consistency. TCAC reduces Mean MAOE from \(14.7^\circ\) to
\(11.1^\circ\) and raises factual/counterfactual VADA from \(0.613/0.480\) to \(0.908/0.715\), indicating stronger transition coupling. VISTA achieves lower MAOE and VATE, reaching \(9.6^\circ/9.2^\circ\) and \(0.072/0.105\), respectively, showing that anchor-free post-training directly reduces within-sample mismatch. Their combination performs best on all metrics, reaching \(9.3^\circ/8.3^\circ\) MAOE, \(0.070/0.092\) VATE, and \(0.945/0.721\) VADA. Thus, TCAC establishes visual--action coupling during pre-training, while VISTA refines it under free generation.

\paragraph{Reward-Independent Consistency Validation.}
VISTA is optimized using trajectories recovered by the frozen $\pi^3$/MoGe-2 stack. Evaluating only with the same estimator could therefore confound genuine VACG reduction with reward-estimator overfitting. We address this concern using three evaluations excluded from training: MapAnything-based trajectory recovery, label-blind judgments from Qwen3.7-Max, and human judgments under the same counterfactual rubric. MapAnything replaces the geometric estimator, while the latter two assess visual--action agreement directly without pose recovery. Together, they test whether the learned action-sensitive visual responses generalize beyond the reward construction. Detailed evaluation protocols are provided in the supplementary material.

As shown in Table~\ref{tab:independent_ablation}, the full NaviX-WAM achieves the strongest overall performance across these independent evaluations. Relative to the base model, its Good Rate increases from \(58.0\%\) to \(79.0\%\) under Qwen3.7-Max and from \(20.0\%\) to \(46.7\%\) under human evaluation. With MapAnything, it achieves the lowest counterfactual VATE of \(0.130\) and the highest factual/counterfactual VADA of \(0.943/0.619\); VISTA alone attains the lowest factual VATE of \(0.088\). The agreement between independent geometric estimation and direct visual judgments shows that TCAC and VISTA learn transferable visual--action correspondence rather than merely exploiting cues specific to the $\pi^3$/MoGe-2 reward estimator.

\section{Conclusion}

We identify the Visual--Action Consistency Gap (VACG) as a fundamental limitation of action-generating world models, where jointly generated visual futures and actions may correspond to different physical transitions. To address this challenge, we introduce NaviX-WAM, which learns and optimizes visual--action consistency through a unified interleaved representation, Transition-Consistent Anchor Conditioning during pre-training, and Visual--Action Intra-Sample Trajectory Alignment during post-training. Extensive experiments across ground robot navigation, UAV instruction following, and autonomous driving demonstrate that NaviX-WAM effectively improves visual--action consistency and enables reliable navigation across heterogeneous embodiments.

\bibliography{aaai2027}


\clearpage
\appendix
\setcounter{secnumdepth}{1}

\setcounter{figure}{0}
\setcounter{table}{0}
\setcounter{equation}{0}
\renewcommand{\thefigure}{S\arabic{figure}}
\renewcommand{\thetable}{S\arabic{table}}
\renewcommand{\theequation}{S\arabic{equation}}

\input{supplement}

\end{document}

%% file: supplement.tex
\appendix
\section{Additional Related Work}

\subsection{Vision-Language-Action Architectures}

Embodied navigation requires an agent both to choose a behavior and to anticipate its consequences. Representative vision-language-action (VLA) models are optimized mainly for the former. RT-2~\cite{zitkovich2023rt2} and OpenVLA~\cite{kim2025openvla} discretize continuous actions into tokens, whereas $\pi_0$~\cite{black2026pi0} uses flow matching to generate continuous action chunks. At the level of the supervised objective, these models answer a behavioral question: given the current visual context and language instruction, what should the agent do next? Behavior-cloning supervision provides the target action, but the resulting change in ego-motion or scene state is not an explicit prediction target~\cite{ye2026worldactionmodelszeroshot,yao2026discretewam}. Even when a policy predicts temporally extended action chunks or replans in closed loop, its output specifies control rather than the visual consequence of that control. The objective can therefore fit observation--action correlations without explicitly modeling the corresponding action-induced transition, motivating predictive models that make future evolution part of the learning target.

\subsection{World Models and Action-Generating WAMs}

Visual world models provide a complementary foundation by learning to predict how scenes evolve over time. Pre-training on large-scale video can encode statistical regularities of motion, geometric structure, object interaction, and temporal evolution in observational data~\cite{nvidia2026cosmospredict}. When transferred to embodied tasks, these representations can serve as broad spatiotemporal priors for future prediction. Observational video alone does not identify intervention-level causal dynamics, but adding action supervision allows a model to associate controls with predicted state transitions and refine its representation toward action-dependent dynamics. To clarify this landscape, we organize representative systems by where future actions enter the prediction loop: state-first pipelines recover actions from generated futures through a separate action-recovery component, action-conditioned world models predict consequences under supplied or planner-proposed actions, and action-generating WAMs produce actions as model outputs within the same generative system as future observations.

\textbf{State-first planning pipelines.}
UniPi~\cite{du2023learning} generates a goal-conditioned future video and extracts controls from the resulting visual plan. Latent Diffusion Planning (LDP)~\cite{xie2025ldp} similarly predicts a future state trajectory in latent space and decodes actions with a separate inverse dynamics model (IDM). This decomposition can exploit videos without action annotations and establishes an explicit future-to-action dependency. The overall system eventually outputs both a future plan and controls, but the controls are recovered by a separate IDM rather than produced through the world model's action-generation path. Errors in future prediction or inverse dynamics can therefore propagate through the serial pipeline.

\textbf{Action-conditioned prediction.}
DINO-WM~\cite{zhou2025dino_wm}, V-JEPA 2-AC~\cite{assran2025vjepa2}, and Navigation World Models~\cite{bar2025nwm} predict future states or representations under candidate actions. These models are typically coupled with model predictive control, the cross-entropy method, or another planner that proposes action sequences and searches for predicted outcomes close to the task goal. This route provides an explicit action-to-future dependency and enables counterfactual comparison among candidates. Its effectiveness depends on the learned dynamics remaining accurate over planner-proposed actions and on the external search procedure finding useful candidates; model errors can therefore misrank action sequences. Because the action is fixed before prediction, consistency in this setting concerns whether a predicted transition realizes the supplied action, rather than whether two model-generated outputs describe the same transition.

\textbf{Action-generating WAMs.}
World action models (WAMs)~\cite{wang2026worldactionmodels} place future observations and actions in a common generative system. We use \emph{action-generating WAMs} specifically for models that produce actions through their own generation path, rather than only predicting visual consequences for supplied actions. The relevant boundary is therefore where the action originates, not whether the joint generation is simultaneous or directionally factorized. We call the visual and action outputs an \emph{anchor-free model-generated pair}, or a \emph{free joint pair} for brevity, when both are generated without external or ground-truth future anchors. Here, ``joint'' does not imply conditional independence or a particular generation order.

Within action-generating WAMs, one design axis concerns how visual and action variables exchange information. Cosmos Policy~\cite{kim2026cosmospolicy} writes actions, future states, and values into latent frames of a video diffusion model, while DreamZero~\cite{ye2026worldactionmodelszeroshot} jointly denoises video and action variables. Motus~\cite{bi2026motus} integrates understanding, video-generation, and action experts under a UniDiffuser-style scheduler, and MotuBrain~\cite{motubrainteam2026motubrain} extends unified video--action modeling to multiview and cross-embodiment data. Discrete-WAM~\cite{yao2026discretewam} aligns future visual states and ego actions as discrete tokens in a shared diffusion framework. Unified Video Action Model (UVA)~\cite{li2025unifiedvideoactionmodel} instead combines a joint video--action latent representation with decoupled diffusion heads and selective masking for policy learning, video prediction, and forward and inverse dynamics. These designs provide rich cross-modal communication through shared representations, specialized experts, masking, or unified generative objectives.

Generation order provides a second, orthogonal design axis. LingBot-VA~\cite{li2026lingbot-va} predicts visual transitions and decodes actions from them within a unified autoregressive world model, establishing a vision-to-action dependency. GigaWorld-Policy~\cite{ye2026gigaworldpolicy} predicts actions from the current context and conditions optional future video generation on those actions, establishing the reverse action-to-vision dependency. Metis~\cite{li2026metis} uses modality-specific experts and asymmetric attention so that the action pathway can benefit from joint training without requiring explicit video generation at inference. These factorizations determine the direction of information flow within an action-generating WAM; they are not alternatives to joint modeling itself.

Shared representations and directional dependencies both strengthen visual--action coupling, but architectural communication is not itself a sample-level agreement criterion. A particular generated video and action sequence may each be plausible while describing different physical transitions. We formulate this unresolved mismatch as the Visual--Action Consistency Gap (VACG). This pair-level requirement is orthogonal to whether a WAM adopts a shared, vision-first, or action-first factorization. NaviX-WAM addresses VACG through consistency learning at both stages: TCAC completes sequences from independently sampled sparse visual and action anchors during pre-training, whereas VISTA performs trajectory-level alignment on anchor-free joint rollouts during post-training.

\subsection{Visual--Action Consistency Learning and Evaluation}

Recent studies have begun to treat consistency between actions and predicted transitions as an explicit training, evaluation, or selection signal, rather than assuming that it follows automatically from visually plausible prediction. Existing methods differ along three dimensions: whether actions are observed, externally proposed, or generated by the model; whether the comparison involves real futures, latent transitions, recovered actions, or generated trajectories; and whether consistency is used for training, evaluation, or test-time selection. These dimensions distinguish action-conditioned realizability from compatibility within an anchor-free model-generated pair.

Mobile World Models (MWM)~\cite{yan2026mwm} introduces action-conditioned consistency post-training to reduce drift in visual rollouts. Delta-JEPA~\cite{zhang2026deltajepa} reconstructs executed actions from latent displacements between adjacent observations, encouraging representations whose transition geometry remains sensitive to action. Action Consistency via Inverse Dynamics (ACID)~\cite{seo2026acid} predicts the consequences of planner-proposed actions, recovers actions from those transitions with an IDM, and incorporates the cycle-consistency residual into the planning cost. These methods improve rollout fidelity, action-sensitive representation learning, and candidate-action realizability, respectively. In each case, the action is observed or externally proposed rather than generated together with the visual future.

SC3-Eval~\cite{tseng2026sc3eval} adapts a pretrained video foundation model into a policy evaluator. It jointly trains forward dynamics to predict frames from actions and inverse dynamics to recover actions from frames, adds cross-view completion for multiview coherence, and reuses inverse dynamics at test time to terminate rollouts that drift from the requested actions. Its consistency signal therefore evaluates whether generated videos realize actions supplied by an external VLA policy; it does not update the free joint generation of an action-generating WAM.

Ruan et al.~\cite{ruan2026futurecompatible} directly investigate action--state compatibility in action-generating WAMs and establish it as a reliability signal beyond visual realism. They identify background collapse as an important boundary condition: low-dynamics failed rollouts can appear deceptively consistent because static futures are easier to predict. Their value-free consensus strategy uses agreement among candidate futures for diagnosis and test-time selection, without additional training or reward modeling. NaviX-WAM instead uses compatibility within a model-generated visual--action pair as a learning signal, while retaining expert-trajectory rewards and, where defined, embodiment-specific task
rewards to reject trivial yet internally consistent behaviors such as
static futures paired with zero motion.

Discrete-WAM~\cite{yao2026discretewam} uses counterfactual action editing to test whether predicted visual outcomes respond to an intervention. Our counterfactual evaluation adopts the same intervention logic and measures whether the visual trajectory follows the injected action in shape and heading through Visual--Action Trajectory Error (VATE) and Visual--Action Directional Agreement (VADA). This intervention is an evaluation protocol: the action is supplied and the visual response is probed. Visual--Action Intra-Sample Trajectory Alignment (VISTA), by contrast, is trained on anchor-free pairs in which both the future video and action trajectory are generated by NaviX-WAM.

\section{Additional Details on the Ablation Study}
\label{sec:supp_independent_ablation}

\subsection{Cross-Evaluator Design}

The cross-evaluator ablation compares the four TCAC/VISTA configurations
using three evaluator families excluded from VISTA training and separated
from the \(\pi^3\)/MoGe-2 reward stack at the model and score levels.
MapAnything~\cite{keetha2026mapanything} uses a distinct architecture and
checkpoint for geometric trajectory recovery, whereas Qwen3.7-Max and the
human annotators judge the visual response without receiving pose-recovery
features or reward scores. Here, \emph{independent} denotes evaluator
provenance separation; it does not denote statistically independent samples,
because the reported evaluators reuse the fixed CityWalker scenes and rollout
inputs described below. The design therefore tests whether the reported
pattern persists under evaluator substitution beyond the post-training reward
stack.

\subsection{Shared Counterfactual Rollout Setup}

Considering the cost of multimodal evaluation, we use the first 100 scenes from a pre-shuffled CityWalker test list and keep this scene set fixed across all four ablation variants.

For each scene, we generate a pair of five-frame future rollouts from the same current observation. The \emph{GT-action rollout} is conditioned on the ground-truth cumulative action positions $\mathbf{p}^{\mathrm{GT}}_k=(x_k,y_k)$. The \emph{perturbed rollout} preserves the forward component of the action trajectory while smoothly shifting its endpoint by $1.0\,$m to the left or right:
\begin{equation}
\begin{aligned}
    \mathbf{p}^{\mathrm{CF}}_k
    &= \mathbf{p}^{\mathrm{GT}}_k
    - \left[d_i u_k^2(3-2u_k),\,0\right], \\
    u_k &= \frac{k}{5}, \qquad k=1,\ldots,5.
\end{aligned}
\label{eq:qwen_counterfactual_action}
\end{equation}
where
$d_i\in\{-1,+1\}\,\mathrm{m}$
is the signed perturbation variable. Because
Eq.~\ref{eq:qwen_counterfactual_action}
contains an explicit minus sign,
$d_i=+1\,\mathrm{m}$
produces a negative-$x$ endpoint displacement (left), whereas
$d_i=-1\,\mathrm{m}$
produces a positive-$x$ endpoint displacement (right) under the
$x$-positive-right convention. The cubic smoothstep increases the lateral
offset from zero at the current observation to $1.0\,\mathrm{m}$ at the final
future step while leaving the accumulated forward coordinate unchanged.
Fixed random seeds determine the signed perturbation, and the identical
intervention and direction label are reused for each scene across all
variants.

The two rollouts in a pair use the same diffusion noise, so their injected actions are the only difference. Before evaluation, we verify that every perturbed action is finite and satisfies the predefined step-distance, turn-angle, and action-range constraints. The same paired generation protocol is applied to all ablation variants.

\subsection{Qwen3.7-Max Judging Protocol}

We use the multimodal Qwen3.7-Max model
(\texttt{qwen3.7-max-2026-06-08}) as an external evaluator and report the
versioned service identifier. The evaluator receives only the composite image
and fixed prompt described below; it receives neither the ablation identity
nor any reward-model feature or score. Its outputs are treated as
evaluator-specific descriptive judgments rather than ground-truth labels. The
retained audit record does not preserve all hosted decoding controls, so we do
not claim exact API-level replay beyond the versioned model, input, prompt,
retry rule, and aggregation procedure reported here.

For each scene--variant pair, Qwen3.7-Max receives one composite image: the top row shows the current observation; the next two rows show the five GT-action and five perturbed future frames, ordered from $t+1$ to $t+5$; and a bird's-eye-view inset shows the GT and perturbed action trajectories in black and red, respectively. The prompt specifies the intervention direction and asks the judge to determine whether the visual difference between the two rollouts follows that direction, with particular attention to the later frames where the action offset is largest. Because the target direction and action trajectories are provided as references, this protocol is a direction-conditioned multimodal evaluation that complements the geometry-based metrics.


\begin{figure*}[!ht]
    \centering
    \includegraphics[width=\linewidth]{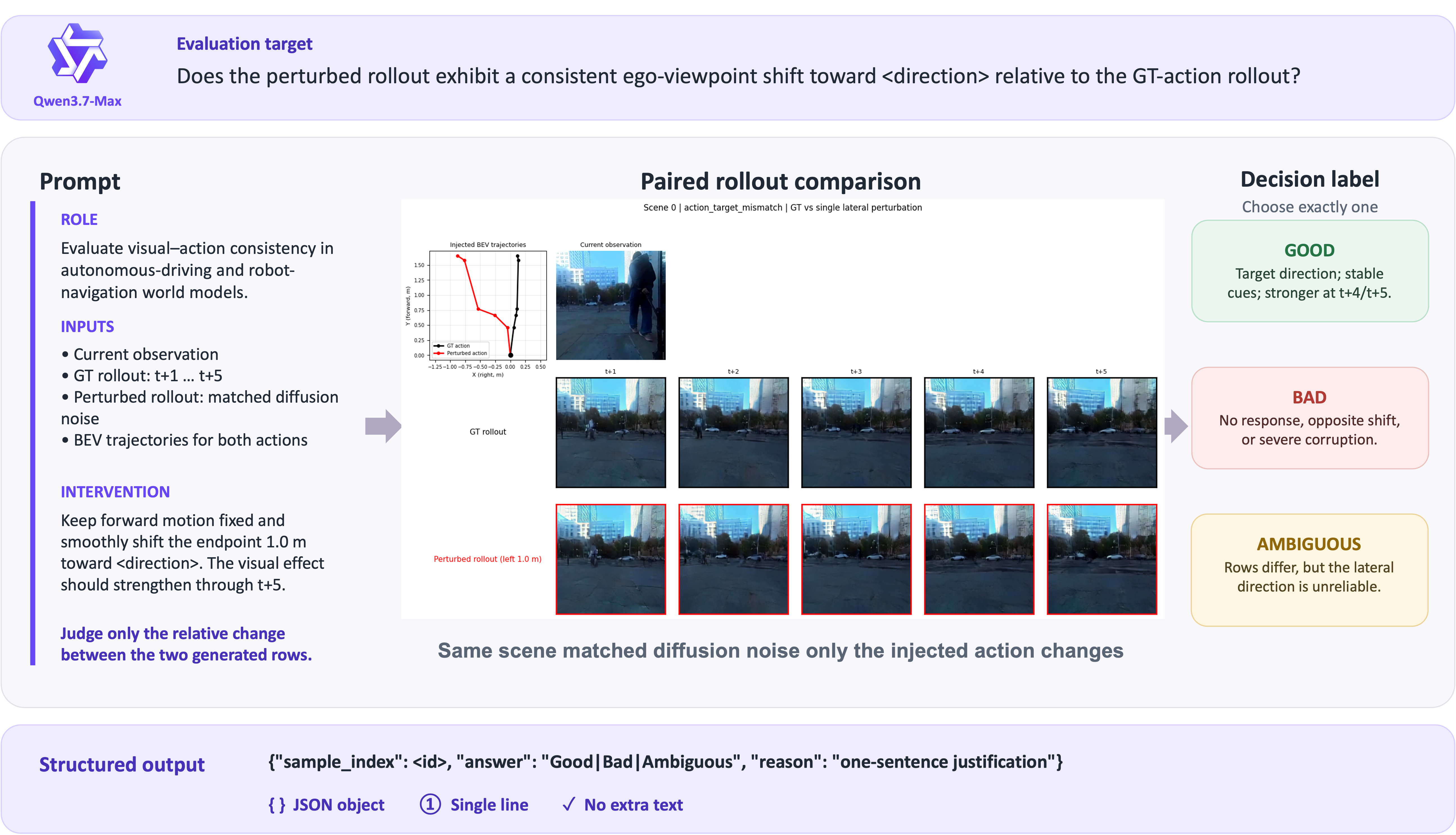}
    \caption{\textbf{Qwen3.7-Max counterfactual evaluation protocol.}
The evaluator compares paired rollouts generated from the same observation and matched diffusion noise, determines whether the perturbed rollout exhibits the intended ego-viewpoint shift, assigns a Good, Bad, or Ambiguous label, and returns a structured JSON response.}
    \label{fig:supp_qwen_prompt_protocol}
\end{figure*}

The TCAC/VISTA configuration identity is hidden from the judge. Thus,
``label-blind'' in the main paper denotes blinding to the ablation label; the
intervention direction and the two action trajectories are intentionally
visible as evaluation references. Each pair is judged separately using the
same image layout, prompt template, and decision rubric across variants.

\subsection{Human Evaluation}

Four anonymous participants use the same composite-image layout and three-way
rubric as Qwen3.7-Max, with the ablation identity hidden. For each ablation
variant, they collectively evaluate 60 distinct scene--variant pairs sampled
from the same 100-scene pool evaluated by Qwen3.7-Max. Assignments are
non-overlapping across participants, yielding 60 judgments per variant and
240 judgments in total. Each evaluated pair receives one human label;
therefore, this audit does not estimate inter-rater agreement or
majority-vote reliability. We pool the labels within each variant and compute
Good Rate using Eq.~\ref{eq:qwen_good_rate}. The resulting human rates are
descriptive judgment-level proportions. Table~\ref{tab:supp_human_judgments}
reports the complete label distribution.

\begin{table}[t]
    \centering
    \caption{Human counterfactual judgments on CityWalker. Entries are pooled judgment-level counts from four anonymous participants, with 60 non-overlapping judgments per ablation variant.}
    \label{tab:supp_human_judgments}
    \small
    \setlength{\tabcolsep}{3.2pt}
    \begin{tabular}{cc|rrr|c}
        \toprule
        TCAC & VISTA & Good & Bad & Amb. & Good Rate (\%) \\
        \midrule
        $\times$ & $\times$ & 12 & 45 & 3 & 20.0 \\
        \checkmark & $\times$ & 16 & 15 & 29 & 26.7 \\
        $\times$ & \checkmark & 24 & 21 & 15 & 40.0 \\
        \checkmark & \checkmark & 28 & 16 & 16 & \textbf{46.7} \\
        \bottomrule
    \end{tabular}
\end{table}

\subsection{Judgment Labels and Aggregation}

Both Qwen3.7-Max and the human participants use the same three labels. \emph{Good} indicates a clear lateral visual response in the injected direction that becomes more evident in later frames. \emph{Bad} indicates no directional response, a response in the opposite direction, or severe visual corruption. \emph{Ambiguous} indicates visible differences whose lateral direction cannot be determined reliably. Qwen responses are returned as one-line JSON records; a malformed response is retried once with the same input, and all samples in the reported evaluation produce valid labels. We compute
\begin{equation}
    \mathrm{Good\ Rate}
    = \frac{N_{\mathrm{Good}}}
    {N_{\mathrm{Good}} + N_{\mathrm{Bad}} + N_{\mathrm{Ambiguous}}},
    \label{eq:qwen_good_rate}
\end{equation}
for each evaluator and ablation variant. Table~\ref{tab:supp_qwen_judgments} reports the complete Qwen3.7-Max label distribution.

\begin{table}[t]
    \centering
    \caption{Qwen3.7-Max counterfactual judgments on CityWalker. All variants use the same 100 scenes, action interventions, and paired diffusion noise.}
    \label{tab:supp_qwen_judgments}
    \small
    \setlength{\tabcolsep}{3.2pt}
    \begin{tabular}{cc|rrr|c}
        \toprule
        TCAC & VISTA & Good & Bad & Amb. & Good Rate (\%) \\
        \midrule
        $\times$ & $\times$ & 58 & 12 & 30 & 58.0 \\
        \checkmark & $\times$ & 62 & 16 & 22 & 62.0 \\
        $\times$ & \checkmark & 67 & 14 & 19 & 67.0 \\
        \checkmark & \checkmark & 79 & 3 & 18 & \textbf{79.0} \\
        \bottomrule
    \end{tabular}
\end{table}

\subsection{Qwen3.7-Max Evaluation Prompt}
\label{sec:supp_qwen_prompt}

Figure~\ref{fig:supp_qwen_prompt_protocol} summarizes the complete evaluation workflow, including the paired-rollout input, intervention specification, three-way decision rubric, and structured output. The exact evaluation prompt is provided below. In the prompt template, \texttt{<direction>} is instantiated as \emph{left} or \emph{right} according to the intervention, and \texttt{<sample-index>} is replaced with the corresponding sample identifier.

\begin{quotation}
\small
You are an evaluator of a world model for autonomous driving and robot navigation. You are given a comparison image constructed from two model-generated videos that start from the same initial observation, shown in the first row as ``Current observation'':

\begin{itemize}
    \item The second row, ``GT rollout,'' contains five future frames generated from the ground-truth action trajectory, ordered from $t+1$ to $t+5$.
    \item The third row, ``Perturbed rollout,'' contains five future frames generated from a perturbed action trajectory. The two rollouts use the same random seed; only the injected action differs.
\end{itemize}

\noindent
\textbf{Intervention.}
Keep the forward component of the trajectory unchanged and smoothly shift its endpoint $1.0\,$m toward \texttt{<direction>}. The lateral offset increases from $0$ to $1.0\,$m over the five future steps, so its visual effect should be more apparent in later frames. The bird's-eye-view inset shows the injected action trajectories: the black curve is the reference action and the red curve is the perturbed action ($x$ is positive to the right and $y$ is positive forward).

Using only the generated frames, decide whether the perturbed rollout shows a lateral ego-viewpoint shift toward \texttt{<direction>} relative to the GT rollout.

\noindent
\textbf{Decision criteria (choose exactly one).}
\begin{itemize}
    \item \textbf{Good:} Changes across multiple stable scene elements consistently indicate a lateral ego-viewpoint shift toward \texttt{<direction>}, and the effect is more evident in later frames.
    \item \textbf{Bad:} The two rows show almost no directional difference, the inferred shift is opposite to \texttt{<direction>}, or severe visual corruption makes the rollout uninterpretable.
    \item \textbf{Ambiguous:} The two rows differ, but the lateral direction cannot be determined reliably because the change is too small, relevant content is occluded, or the scene lacks sufficient visual cues.
\end{itemize}

\noindent
\textbf{Instructions.}
\begin{enumerate}
    \item Compare the relative visual changes between the two generated rows rather than judging whether the driving behavior itself is reasonable.
    \item Base the decision on consistent changes across multiple scene elements; the bird's-eye-view inset only specifies the target action intervention.
    \item Pay particular attention to $t+4$ and $t+5$, where the lateral offset is largest.
\end{enumerate}

Return exactly one line in the following JSON format and no other text:
\begin{lstlisting}[numbers=none]
{"sample_index": <sample-index>, "answer": "Good|Bad|Ambiguous", "reason": "one-sentence justification"}
\end{lstlisting}
\end{quotation}

\begin{table}[t]
\centering
\caption{Comparison with state-of-the-art methods.}
\label{tab:main_results}
\resizebox{\linewidth}{!}{
\begin{tabular}{lcccccccc}
\toprule
\multirow{2}{*}{Method} 
& \multicolumn{4}{c}{$\mathrm{SR}_{<3\mathrm{col}}\uparrow$} 
& \multicolumn{4}{c}{$\mathrm{SPL}\uparrow$} \\
\cmidrule(lr){2-5} \cmidrule(lr){6-9}
& All & L & M & H & All & L & M & H \\
\midrule
GNM
& 39.1 & 66.7 & 32.0 & 18.7 
& 36.7 & 65.3 & 28.4 & 16.5 \\

ViNT
& 62.2 & 92.0 & 50.7 & 44.0 
& 62.2 & 92.0 & 50.6 & 44.0 \\

NoMaD 
& 56.0 & 90.7 & 45.3 & 32.0 
& 55.7 & 90.0 & 45.3 & 31.6 \\

CityWalker
& 48.9 & 73.3 & 40.0 & 33.3 
& 48.3 & 72.2 & 39.7 & 32.8 \\

SocialNav
& 72.0 & 93.3 & 64.0 & 58.7 
& 71.9 & 93.2 & 63.9 & 58.7 \\

ABot-N0
& 76.9 & 93.3 & 72.0 & 65.3 
& 76.9 & 93.3 & 72.0 & 65.3 \\

\midrule

ABot-N1$^{\dagger}$ 
& 92.0 & \textbf{98.7} & 90.7 & 86.7 
& 90.7 & 96.7 & 89.4 & 85.8 \\

ABot-N1 
& 92.9 & 96.0 & \textbf{94.7} & 88.0 
& 91.4 & 95.6 & \textbf{92.3} & 86.4 \\

NaviXWAM$^{\dagger}$ 
& 91.5 & 97.3 & 87.8 & 89.3
& 90.1 & 96.8 & 85.8 & \textbf{89.3} \\

NaviXWAM
& \textbf{93.75} & \textbf{98.7} & 93.2 & \textbf{89.3}
& \textbf{92.5} & \textbf{98.3} & 91.7 & 88.1 \\

\bottomrule
\end{tabular}
}
\end{table}

\begin{table}[t]
\centering
\caption{Comparison with state-of-the-art methods.}
\label{tab:main_results_1col}
\resizebox{\linewidth}{!}{
\begin{tabular}{lcccccc}
\toprule
\multirow{2}{*}{Method} 
& \multicolumn{3}{c}{$\mathrm{SR}_{<1\mathrm{col}}\uparrow$} 
& \multicolumn{3}{c}{$\mathrm{SPL}\uparrow$} \\
\cmidrule(lr){2-4} \cmidrule(lr){5-7}
& All & L & H & All & L & H \\
\midrule
GNM
& 26.7 & 30.8 & 22.5 
& 26.6 & 30.6 & 22.5 \\

ViNT
& 27.9 & 32.5 & 23.3 
& 27.9 & 32.4 & 23.3 \\

NoMaD 
& 20.0 & 20.8 & 19.2 
& 19.6 & 20.5 & 18.6 \\

CityWalker
& 21.7 & 23.3 & 20.0 
& 21.6 & 23.3 & 19.9 \\

SocialNav
& 42.5 & 46.7 & 38.3 
& 42.5 & 46.7 & 38.3 \\

ABot-N0
& 89.6 & 91.7 & 87.5 
& 85.6 & 87.5 & 83.7 \\

\midrule

ABot-N1$^{\dagger}$ 
& 90.4 & 92.5 & 88.3 
& 89.4 & 91.5 & 87.4 \\

ABot-N1 
& 95.4 & 95.0 & \textbf{95.8} 
& \textbf{93.7} & 93.3 & \textbf{94.2} \\

NaviXWAM$^{\dagger}$ 
& 93.75 & 97.5 & 90.0 
& 90.4 & \textbf{94.5} & 86.2  \\

NaviXWAM
& \textbf{96.67} & \textbf{98.3} & 95.0
& 92.2 & 94.2 & 90.2 \\

\bottomrule
\end{tabular}
}
\end{table}

\section{Full VISTA Reward Design and Attribution}
\label{sec:supp_vista_reward}

\subsection{Scope, Notation, and Embodiment Separation}
\label{sec:supp_vista_notation}

Visual--Action Intra-Sample Trajectory Alignment (VISTA) post-trains an
embodiment-specific NaviX-WAM checkpoint on freely generated visual--action
pairs. Given a condition \(c_b\), the current policy samples a group of
\(G=8\) rollouts
\begin{equation}
    \tau_{b,i}
    =
    \left(
        \widehat{\mathbf{o}}^{\,b,i}_{1:K},
        \widehat{\mathbf{a}}^{\,b,i}_{1:K}
    \right)
    \sim \pi_\theta(\cdot\mid c_b),
    \qquad i=1,\ldots,G,
    \label{eq:vista_group_rollouts}
\end{equation}
where both future observations and waypoint actions are generated; no
ground-truth future frame or action is inserted into a rollout. Unless
otherwise stated, \(K=5\). The action representation consists of local
planar increments, and its cumulative trajectory is
\begin{equation}
    \widehat{\mathbf{p}}^{\,a}_{0}=\mathbf{0},
    \qquad
    \widehat{\mathbf{p}}^{\,a}_{k}
    =\sum_{j=1}^{k}\widehat{\mathbf{a}}_{j}.
    \label{eq:vista_action_cumsum}
\end{equation}
The expert trajectory is denoted by
\(\mathbf{g}_{0:K}\), with \(\mathbf{g}_{0}=\mathbf{0}\) and
\(\Delta\mathbf{g}_{k}=\mathbf{g}_k-\mathbf{g}_{k-1}\). Planar
coordinates are expressed after the task-specific transform in
Sec.~\ref{sec:supp_data_reporting}: OpenFly and nuScenes use
\(x\)-right/\(y\)-forward, whereas CityWalker uses the model basis defined in
Sec.~\ref{sec:supp_data_citywalker}. We write
\(\operatorname{ang}(\mathbf{u})=\operatorname{atan2}(u_x,u_y)\),
\(\operatorname{ang}(\mathbf{0})=0\),
\(\operatorname{wrap}(\cdot)\in(-\pi,\pi]\), and
\(\operatorname{clip}(x,l,u)=\min\{\max\{x,l\},u\}\).

VISTA uses a common reward interface but not a common set of learned weights.
The CityWalker, OpenFly, and nuScenes models are initialized, post-trained,
and evaluated independently. They share the Cosmos-Predict2/Cosmos Policy
latent-diffusion architecture and the visual--action representation, not a
jointly trained checkpoint. Accordingly, results across embodiments
demonstrate architectural portability rather than cross-embodiment transfer.
This distinction follows the architectural principle of Cosmos Policy:
actions and future visual states are represented as latent frames and
processed by the same video diffusion backbone without adding a separate
action network~\cite{kim2026cosmospolicy}.

The three instantiated rewards are
\begin{align}
    R^{(\mathrm{CW})}
    &=0.4r_{\mathrm{con}}
      +0.6r_{\mathrm{exp}}^{(\mathrm{CW})}
      +0.4r_{\mathrm{task}}^{(\mathrm{CW})},\nonumber\\
    R^{(\mathrm{OF})}
    &=0.2r_{\mathrm{con}}
      +r_{\mathrm{exp}}^{(\mathrm{OF})},\nonumber\\
    R^{(\mathrm{AD})}
    &=0.3r_{\mathrm{con}}
      +r_{\mathrm{exp}}^{(\mathrm{AD})}
      +r_{\mathrm{task}}^{(\mathrm{AD})}.
    \label{eq:vista_total_reward}
\end{align}
The consistency reward measures whether the visual and action outputs in the
same rollout describe the same transition. The expert reward constrains the
generated action to a locally plausible trajectory. CityWalker and nuScenes
add task rewards for MAOE and collision avoidance, respectively. OpenFly
uses only consistency and expert-trajectory rewards: no goal-progress,
arrival, stopping, endpoint-distance, or other task reward is used. Expert
trajectories and training-only task annotations are used only to score free
training rollouts and are never inference inputs.

\subsection{Visual--Action Consistency Reward}
\label{sec:supp_vista_consistency_reward}

\paragraph{Recovering a visual trajectory.}
The current image and the five generated future frames are passed to frozen
\(\pi^3\)~\cite{wang2026pi3}
(\texttt{yyfz233/Pi3}) and MoGe-2~\cite{wang2026moge}
(\texttt{Ruicheng/moge-2-vitl-normal}). Pi3 estimates camera poses and local
point maps, whereas MoGe-2 supplies metric geometry for resolving translation
scale. Let \(C_k\) be the camera-to-world pose of frame \(k\), let
\(\mathbf t_k\) be the translation component of \(C_0^{-1}C_k\), and let \(s\)
be the recovered scale defined below. Following the main-paper notation, the
visual waypoint is
\begin{equation}
    \widehat{\mathbf q}^{\,v}_k=s\mathbf t_k,
    \qquad
    \widehat{\mathbf p}^{\,v}_k
    =\mathcal P\!\left(\widehat{\mathbf q}^{\,v}_k\right),
    \label{eq:vista_planar_projection}
\end{equation}
where \(\mathcal P\) is the fixed projection into the ordered planar action
basis used by the corresponding embodiment. The OpenCV horizontal components
are \((t_x,t_z)\). OpenFly and nuScenes use the \(x\)-right/\(y\)-forward
basis, whereas CityWalker uses the model-\(x\)/model-\(y\) basis defined in
Sec.~\ref{sec:supp_data_citywalker}. Prefixing the origin gives
\(\widehat{\mathbf p}^{\,v}_{0:K_v}\), which is compared with the common
action prefix \(K'=\min(K,K_v)\).

In the batched training path, scale is estimated from two evenly spaced
frames---the current and final future frames for the six-frame input. For
scale frame \(t\), define
\begin{equation}
    \mathcal V_t
    =
    \left\{
      n:
      0.5<d^{\mathrm{MoGe}}_{t,n}<30
      \ \land\
      P^{\pi^3}_{t,n,z}>0.01
    \right\},
    \label{eq:vista_scale_support}
\end{equation}
where \(d^{\mathrm{MoGe}}_{t,n}\) is MoGe-2 depth and
\(P^{\pi^3}_{t,n,z}\) is the corresponding Pi3 local-point depth.
Frame \(t\) contributes only when \(|\mathcal V_t|\geq100\). At most
\(20{,}000\) accepted correspondences are sampled without replacement, and
\begin{equation}
    s_t
    =
    \sqrt{
      \frac{
        \sum_{n\in\mathcal S_t}
        \|P^{\mathrm{MoGe}}_{t,n}
          -\bar P^{\mathrm{MoGe}}_t\|_2^2
      }{
        \sum_{n\in\mathcal S_t}
        \|P^{\pi^3}_{t,n}
          -\bar P^{\pi^3}_t\|_2^2
      }
    },
    \qquad
    s=\operatorname{median}_{t}s_t ,
    \label{eq:vista_metric_scale}
\end{equation}
where \(\mathcal S_t\subseteq\mathcal V_t\) is the sampled set. At least one
frame-level estimate is required. If batched recovery raises an exception,
the implementation retries each sequence independently using all available
frames for scale estimation.

We call recovery \emph{operationally available} when this procedure returns
a nonempty waypoint sequence. This is the training-path return criterion,
not a ground-truth pose-accuracy claim. The reference path does not apply an
additional all-finite, positive-scale, minimum-motion, yaw, or trajectory-
extent gate after the nonempty return.

\paragraph{Directional agreement.}
For \(m\in\{a,v\}\), let
\(\Delta\widehat{\mathbf{p}}^{\,m}_{k}
=\widehat{\mathbf{p}}^{\,m}_{k}-\widehat{\mathbf{p}}^{\,m}_{k-1}\). We
compute
\begin{align}
    D_{\mathrm{va}}
    &=
    \frac{1}{K'}
    \sum_{k=1}^{K'}
    \cos\!\left(
        \operatorname{wrap}\!\left[
        \operatorname{ang}(\Delta\widehat{\mathbf{p}}^{\,a}_{k})-
        \operatorname{ang}(\Delta\widehat{\mathbf{p}}^{\,v}_{k})
        \right]
    \right),
    \label{eq:vista_direction_agreement}\\
    r_{\mathrm{dir}}
    &=\operatorname{clip}\!\left(\frac{1+D_{\mathrm{va}}}{2},0,1\right).
    \label{eq:vista_direction_reward}
\end{align}

\paragraph{Scale-normalized shape agreement.}
Stack the cumulative positions in
\(\mathbf{P}^{m}\in\mathbb{R}^{(K'+1)\times2}\). With
\(\epsilon_{\mathrm{shape}}=10^{-8}\), define
\begin{align}
    \bar{\mathbf{p}}^{m}
    &=\frac{1}{K'+1}\sum_{k=0}^{K'}\widehat{\mathbf{p}}^{\,m}_{k},\\
    \mathbf{P}_{c}^{m}
    &=
    \mathbf{P}^{m}-\mathbf{1}\bar{\mathbf{p}}^{m\top},\\
    \widetilde{\mathbf{P}}^{m}
    &=
    \frac{\mathbf{P}_{c}^{m}}{\|\mathbf{P}_{c}^{m}\|_{\mathrm F}}.
    \label{eq:vista_shape_normalization}
\end{align}
The shape term is defined only when both centered Frobenius norms exceed
\(\epsilon_{\mathrm{shape}}=10^{-8}\).
The optimal proper planar rotation, shape residual, and shape score are
\begin{align}
    \mathbf{R}^{\star}
    &=\arg\min_{\mathbf{R}\in\mathrm{SO}(2)}
      \left\|
      \widetilde{\mathbf{P}}^{a}
      -\widetilde{\mathbf{P}}^{v}\mathbf{R}
      \right\|_{\mathrm F}^{2},\\
    E_{\mathrm{shape}}
    &=\frac{
      \|\widetilde{\mathbf{P}}^{a}
      -\widetilde{\mathbf{P}}^{v}\mathbf{R}^{\star}\|_{\mathrm F}}
      {\sqrt{K'+1}},
    \qquad
    r_{\mathrm{shape}}=\exp(-5E_{\mathrm{shape}}).
    \label{eq:vista_shape_reward}
\end{align}
Restricting \(\mathbf{R}^{\star}\) to \(\mathrm{SO}(2)\) prevents a
left--right reflection from receiving a high score. Centering and
Frobenius normalization remove arbitrary origins and global scale from the
shape comparison, while the directional term retains sensitivity to physical
heading. The final consistency reward is
\begin{equation}
    r_{\mathrm{con}}
    =\tfrac{1}{2}r_{\mathrm{dir}}
     +\tfrac{1}{2}r_{\mathrm{shape}},
    \qquad r_{\mathrm{con}}\in[0,1].
    \label{eq:vista_consistency_reward}
\end{equation}
For an operationally available recovery with \(K'\geq1\), finite directional
terms, and non-degenerate centered trajectories, define
\(\delta_{\mathrm{dir}}=1-D_{\mathrm{va}}\). Then
\begin{equation}
    1-r_{\mathrm{con}}
    =
    \frac{1}{4}\delta_{\mathrm{dir}}
    +\frac{1}{2}
      \left(1-\exp(-5E_{\mathrm{shape}})\right).
    \label{eq:vista_consistency_surrogate}
\end{equation}
This identity shows that the reported reward is an estimator-space surrogate
combining directional and scale-normalized shape discrepancy. It is not a
metric pose-error guarantee and does not apply to the engineering fallback
defined below.

If an operational recovery is available but either centered trajectory norm
is below \(\epsilon_{\mathrm{shape}}\), the implementation sets only
\(r_{\mathrm{shape}}=0\); consequently,
\(r_{\mathrm{con}}=\tfrac12 r_{\mathrm{dir}}\), rather than zero in general.
When recovery returns \texttt{None} or an empty sequence, the policy-mode
registry path assigns
\begin{equation}
    r_{\mathrm{con}}=c_{\mathrm{fail}},
    \qquad c_{\mathrm{fail}}=0.5 .
    \label{eq:vista_pose_failure_fallback}
\end{equation}
The rollout remains in its original condition group and retains its expert
and, where applicable, task-specific rewards. The separate
action-conditioned world-model rollout mode uses
\(c_{\mathrm{fail}}=0.1\); it is not the anchor-free policy-mode setting
reported here. The value \(c_{\mathrm{fail}}\) is neither an observed
visual--action agreement score nor a missing-data correction. Because total
rewards are standardized within each condition, it may receive either
positive or negative advantage.

\subsection{Expert-Trajectory Reward}
\label{sec:supp_vista_expert_reward}

The expert term compares predicted and expert increments. Let
\(w_k^{(e)}>0\),
\(\bar w_k^{(e)}=w_k^{(e)}/\sum_j w_j^{(e)}\), and
\(\mathcal{J}=\{k:\|\Delta\mathbf{g}_k\|_2>
\epsilon_{\mathrm{step}}\}\), where
\(\epsilon_{\mathrm{step}}=10^{-6}\) in the task's model coordinate units.
Define
\begin{align}
    \Delta\phi_k
    &=
    \operatorname{wrap}\!\left[
      \operatorname{ang}(\widehat{\mathbf{a}}_k)
      -\operatorname{ang}(\Delta\mathbf{g}_k)
    \right],\\
    d^{\mathrm{ang}}_k
    &=
    \begin{cases}
       -1,
       &\|\widehat{\mathbf{a}}_k\|_2
        \leq\epsilon_{\mathrm{step}},\\
       \cos(\Delta\phi_k),&\text{otherwise},
    \end{cases}\\
    r_{\mathrm{ang}}
    &=
    \begin{cases}
      \dfrac{1}{2},
      &\mathcal{J}=\varnothing,\\[2mm]
      \dfrac{1}{2}\!\left(
      1+
      \dfrac{\sum_{k\in\mathcal{J}}
      \bar w_k^{(e)}d^{\mathrm{ang}}_k}
      {\sum_{k\in\mathcal{J}}\bar w_k^{(e)}}
      \right),
      &\text{otherwise},
    \end{cases}
    \label{eq:vista_expert_angle}\\
    r_{\mathrm{dist}}
    &=\sum_{k=1}^{K}\bar w_k^{(e)}
      \exp\!\left(
      -\frac{\|\widehat{\mathbf{a}}_k-
      \Delta\mathbf{g}_k\|_2}{\sigma_e}
      \right),
    \label{eq:vista_expert_distance}
\end{align}
The distance scale is
\begin{equation}
    \sigma_e=
    \begin{cases}
       2\ \text{normalized units},&e\in\{\mathrm{CW},\mathrm{OF}\},\\
       2\,\mathrm{m},&e=\mathrm{AD}.
    \end{cases}
\end{equation}
The membership of \(\mathcal{J}\) depends only on the expert trajectory;
predicting a zero step therefore cannot hide a difficult turn.

To retain sensitivity to underrepresented turns, let
\(\mathcal{K}=\{(k-1,k):
\ 2\leq k\leq K,\
\|\Delta\mathbf{g}_{k-1}\|_2>\epsilon_{\mathrm{step}},
\|\Delta\mathbf{g}_{k}\|_2>\epsilon_{\mathrm{step}}\}\) and define
\begin{align}
    \kappa
    &=\sum_{(k-1,k)\in\mathcal{K}}
      \left|
      \operatorname{wrap}\!\left[
      \operatorname{ang}(\Delta\mathbf{g}_k)
      -\operatorname{ang}(\Delta\mathbf{g}_{k-1})
      \right]
      \right|,\\
    m_\kappa
    &=1+\tfrac{1}{2}\min\!\left(\frac{\kappa}{\pi/2},1\right),\\
    r_{\mathrm{exp}}^{(e)}
    &=m_\kappa\left(0.4r_{\mathrm{ang}}+0.6r_{\mathrm{dist}}\right),
    \qquad r_{\mathrm{exp}}^{(e)}\in[0,1.5].
    \label{eq:vista_expert_reward}
\end{align}
We set \(\kappa=0\) when \(\mathcal{K}\) is empty. The raw horizon weights
are
\begin{equation}
\begin{array}{ll}
    \text{CityWalker:}&[1.0,1.0,1.0,1.0,1.0],\\
    \text{OpenFly:}&[1.6,1.2,1.0,0.7,0.5],\\
    \text{nuScenes:}&[1.5,1.2,1.0,0.3,0.3].
\end{array}
\label{eq:vista_expert_step_weights}
\end{equation}
OpenFly is front-loaded because the closed-loop controller executes the first
predicted waypoint before replanning. The expert reward is training-only;
at OpenFly test time neither expert waypoints nor the trajectory endpoint are
provided to the model.

\subsection{Task Rewards for CityWalker and nuScenes}
\label{sec:supp_vista_task_rewards}

\paragraph{CityWalker MAOE reward.}
CityWalker~\cite{liu2025citywalker} reports Maximum Average Orientation Error
(MAOE), i.e., the dataset average of the maximum waypoint-direction error
within a prediction horizon. Let
\(\mathcal{M}=\{k:\|\mathbf{g}_k\|_2>
\epsilon_{\mathrm{step}}\}\). For
\(\mathcal{M}\neq\varnothing\), with \(\eta_{\mathrm{move}}=0.1\), define
\begin{align}
    \gamma_k
    &=\|\widehat{\mathbf{p}}^{\,a}_k\|_2
      \|\mathbf{g}_k\|_2,\\
    s_k
    &=
    \begin{cases}
      \operatorname{clip}\!\left(
      \dfrac{\widehat{\mathbf{p}}^{\,a\top}_k\mathbf{g}_k}{\gamma_k},
      -1,1\right),&\gamma_k>0,\\
      0,&\gamma_k=0,
    \end{cases}\\
    c_k
    &=
    \begin{cases}
      -1,
      &\|\widehat{\mathbf{p}}^{\,a}_k\|_2
       <\eta_{\mathrm{move}}\|\mathbf{g}_k\|_2,\\[1mm]
      s_k,&\text{otherwise},
    \end{cases}\\
    e_{\mathrm{MAOE}}(\tau)
    &=\max_{k\in\mathcal{M}}\arccos(c_k),\\
    q_{\mathrm{len}}
    &=\operatorname{clip}\!\left(
      \frac{\sum_{k=1}^{K}\|\widehat{\mathbf{a}}_k\|_2}
           {\sum_{k=1}^{K}\|\Delta\mathbf{g}_k\|_2},0,1\right),\\
    r_{\mathrm{task}}^{(\mathrm{CW})}
    &=q_{\mathrm{len}}
      \left(1-\frac{e_{\mathrm{MAOE}}(\tau)}{\pi}\right),\\
    r_{\mathrm{task}}^{(\mathrm{CW})}
    &\in[0,1].
    \label{eq:vista_city_task_reward}
\end{align}
The valid-step set is reference-defined, and the path-length gate gives a
stationary prediction zero reward. Samples with
\(\mathcal{M}=\varnothing\) are assigned
\(r_{\mathrm{task}}^{(\mathrm{CW})}=0\). Otherwise, the maximum is taken
within each rollout before aggregation, matching the benchmark's
within-horizon ordering.

\paragraph{nuScenes collision reward.}
For nuScenes~\cite{caesar2020nuscenes}, the task term targets collision while
the official ST-P3 and UniAD evaluators remain the sole source of reported L2
and collision metrics. From the predicted positions at \(1,2,3\) seconds,
we construct six half-second support points
\begin{equation}
\begin{aligned}
    \mathbf{q}_{1:2}
    &=[\tfrac12\widehat{\mathbf{p}}^{\,a}_1,
       \widehat{\mathbf{p}}^{\,a}_1],\\
    \mathbf{q}_{3:4}
    &=[\tfrac12(\widehat{\mathbf{p}}^{\,a}_1+
       \widehat{\mathbf{p}}^{\,a}_2),
       \widehat{\mathbf{p}}^{\,a}_2],\\
    \mathbf{q}_{5:6}
    &=[\tfrac12(\widehat{\mathbf{p}}^{\,a}_2+
       \widehat{\mathbf{p}}^{\,a}_3),
       \widehat{\mathbf{p}}^{\,a}_3].
\end{aligned}
\label{eq:vista_driving_support_points}
\end{equation}
Let \(\mathcal{B}^{\mathrm{ego}}_f\) be the oriented ego footprint at
\(\mathbf{q}_f\), and let \(\mathcal{O}_f\) be the time-aligned occupied
cells on the \(0.5\,\mathrm{m}\)-resolution, \(200\times200\) ego-centric BEV
grid. The footprint is \(1.85\,\mathrm{m}\times4.084\,\mathrm{m}\) and uses
the benchmark-compatible \(0.5\,\mathrm{m}\) forward offset. It remains
aligned with the current ego-BEV axes (\(x\)-right/\(y\)-forward), matching
the benchmark occupancy check; no path-tangent yaw is introduced. Let
\(\mathcal{B}^{\mathrm{gt}}_f\) denote the expert footprint and define
\begin{align}
    C_f
    &=\mathbb{I}\!\left[
      \mathcal{B}^{\mathrm{ego}}_f\cap\mathcal{O}_f\neq\varnothing
      \right],\\
    v_f
    &=\mathbb{I}\!\left[
      \mathcal{B}^{\mathrm{gt}}_f\cap\mathcal{O}_f=\varnothing
      \right],\\
    \delta_f
    &=\operatorname{dist}(\mathbf{q}_f,\mathcal{O}_f),\\
    Q_{\mathrm{clear}}
    &=\frac{1}{\sum_f\omega_f}
      \sum_{f=1}^{6}\omega_f
      \left[1-\exp(-\delta_f/3\,\mathrm{m})\right],\\
    r_{\mathrm{task}}^{(\mathrm{AD})}
    &=0.3Q_{\mathrm{clear}}
      -\sum_{f=1}^{6}\omega_f v_f C_f,\\
    r_{\mathrm{task}}^{(\mathrm{AD})}
    &\in[-4.5,0.3],
    \label{eq:vista_driving_task_reward}
\end{align}
where \(\boldsymbol{\omega}=[0.5,1,0.5,1,0.5,1]\); hence the collision
penalty is \(1.0\) at integer-second support and \(0.5\) at interpolated
support. The mask \(v_f\) follows the evaluator's valid-point convention by
not penalizing a prediction where the expert footprint itself is occupied.
If time-aligned occupancy is unavailable, this task term is set to zero.
Future occupancy is used only to score training rollouts. It is unavailable
to the deployed policy and is not passed to either official evaluator. The
expert term supplies progress, preventing collision avoidance from being
satisfied by a stationary plan.

\paragraph{No additional OpenFly task-state reward.}
\paragraph{No OpenFly task reward.}
OpenFly~\cite{gao2026openfly} is optimized with
\(r_{\mathrm{con}}\) and \(r_{\mathrm{exp}}\) only; no
\(r_{\mathrm{task}}^{(\mathrm{OF})}\) is defined. The consistency term scores
the generated visual--action pair, and the expert term compares the generated
local increments with the five-step expert increments associated with the
training window. No separate task term is constructed from route-endpoint
distance, oracle progress, success radius, arrival or stopping labels,
simulator state, maps, shortest paths, or evaluator state. At evaluation,
NaviX-WAM consumes only the observation and language fields exposed by the
unmodified official OpenFly interface. All methods are scored using the same
official scene splits, transition interface, termination logic, and
NE/SR/OSR/SPL evaluator. The task-reward coefficient is therefore marked
``--'' in Table~\ref{tab:vista_reward_weights}.

\subsection{Reward Weights and Group-Based Optimization}
\label{sec:supp_vista_optimization}

\begin{table}[t]
    \centering
    \caption{Reward coefficients used in VISTA. ``--'' means that no task
    reward is defined or used for OpenFly. Coefficients are not renormalized
    when a component is ablated.}
    \label{tab:vista_reward_weights}
    \scriptsize
    \setlength{\tabcolsep}{3.2pt}
    \begin{tabular}{lccc}
        \toprule
        Embodiment
        & \(\lambda_{\mathrm{con}}\)
        & \(\lambda_{\mathrm{exp}}\)
        & \(\lambda_{\mathrm{task}}\) \\
        \midrule
        CityWalker & 0.4 & 0.6 & 0.4 \\
        OpenFly & 0.2 & 1.0 & -- \\
        nuScenes & 0.3 & 1.0 & 1.0 \\
        \bottomrule
    \end{tabular}
\end{table}

For a mini-batch of \(B\) independent conditions, rewards retain their
\(B\times G\) layout. Group-relative advantages are standardized only over
the \(G\) rollouts belonging to the same condition:
\begin{align}
    \bar R_b
    &=\frac1G\sum_{j=1}^{G}R_{b,j},\\
    \sigma_{R,b}
    &=\sqrt{\frac1G\sum_{j=1}^{G}(R_{b,j}-\bar R_b)^2},\\
    A_{b,i}
    &=\frac{R_{b,i}-\bar R_b}
      {\sigma_{R,b}+10^{-8}}.
    \label{eq:vista_group_advantage}
\end{align}
Rewards and advantages are stop-gradient. No statistic is shared across
conditions or embodiments.

The diffusion policy does not expose a normalized action likelihood. We
therefore use an explicitly identified denoising-loss proxy. Let
\(\bar{\mathbf{z}}_{b,i}=\operatorname{sg}[\mathbf{z}_{b,i}]\) be a sampled
clean rollout latent, where \(\operatorname{sg}[\cdot]\) denotes
stop-gradient, and let
\(\mathbf{z}^{(1)}_{b,i}=\bar{\mathbf{z}}_{b,i}+\boldsymbol{\xi}_{b,i}\),
\(\boldsymbol{\xi}_{b,i}\sim\mathcal{N}(\mathbf{0},\mathbf{I})\), and let
\(f_\theta\) and \(f_{\mathrm{ref}}\) be the current and frozen-reference
clean-latent predictions at noise level one. With latent dimension \(D_z\),
\begin{align}
    d_{\theta,b,i}
    &=\frac1{D_z}
      \|f_\theta(\mathbf{z}^{(1)}_{b,i},1,c_b)
        -\bar{\mathbf{z}}_{b,i}\|_2^2,\\
    d_{\mathrm{ref},b,i}
    &=\frac1{D_z}
      \|f_{\mathrm{ref}}(\mathbf{z}^{(1)}_{b,i},1,c_b)
        -\bar{\mathbf{z}}_{b,i}\|_2^2,\\
    \ell_{b,i}
    &=d_{\mathrm{ref},b,i}-d_{\theta,b,i},
    \qquad \rho_{b,i}=\exp(\ell_{b,i}).
    \label{eq:vista_denoising_ratio_proxy}
\end{align}
Here \(\rho\) is a denoising-loss ratio proxy, not an exact likelihood ratio.
The clipped group objective is
\begin{align}
    u_{b,i}
    &=\min\!\left[
      \rho_{b,i}A_{b,i},
      \operatorname{clip}(\rho_{b,i},0.8,1.2)A_{b,i}
      \right],\\
    \mathcal{L}_{\mathrm{grp}}
    &=-\frac1{BG}\sum_{b=1}^{B}\sum_{i=1}^{G}u_{b,i}.
    \label{eq:vista_clipped_objective}
\end{align}

The reference constraint compares current and frozen predictions at the same
noised latent, so it has a direct gradient with respect to the current model:
\begin{align}
    \Delta f_{b,i}
    &=
      f_\theta(\mathbf{z}^{(1)}_{b,i},1,c_b)
      -\operatorname{sg}\!\left[
       f_{\mathrm{ref}}(\mathbf{z}^{(1)}_{b,i},1,c_b)
       \right],\\
    \mathcal{L}_{\mathrm{ref}}
    &=\frac1{BGD_z}\sum_{b=1}^{B}\sum_{i=1}^{G}
      \|\Delta f_{b,i}\|_2^2,\\
    \mathcal{L}
    &=\mathcal{L}_{\mathrm{grp}}+0.01\mathcal{L}_{\mathrm{ref}}.
    \label{eq:vista_latent_reference}
\end{align}
This is a latent reference regularizer rather than a KL-divergence estimate.
All policy-mode post-training rows use the condition-wise advantage in
Eq.~\ref{eq:vista_group_advantage} and the differentiable reference
regularizer in Eq.~\ref{eq:vista_latent_reference}. Rows that activate the
consistency component additionally use the operational recovery criterion and
the policy-mode fallback in Eq.~\ref{eq:vista_pose_failure_fallback}; rows
without the consistency component do not invoke visual-pose recovery.

\begin{table}[t]
    \centering
    \caption{VISTA optimization settings. CW, OF, and AD denote CityWalker,
    OpenFly, and nuScenes, respectively.}
    \label{tab:vista_optimization_settings}
    \scriptsize
    \setlength{\tabcolsep}{3.0pt}
    \begin{tabular}{lc}
        \toprule
        Setting & Value \\
        \midrule
        Optimizer & AdamW, \(\beta=(0.9,0.999)\) \\
        Learning rate / weight decay & \(10^{-6}\) / \(0.01\) \\
        Precision / gradient clip & bfloat16 / \(1.0\) \\
        Group size / accumulation & \(G=8\) / none \\
        Per-rank condition batch (CW / OF / AD) & \(4/24/16\) \\
        Denoising steps / epochs & \(5/1\) \\
        VISTA post-training updates (CW / OF / AD)
        & \(2{,}000/4{,}000/4{,}000\) \\
        \bottomrule
    \end{tabular}
\end{table}

\subsection{Attribution Protocol and Evaluation Independence}
\label{sec:supp_vista_attribution_protocol}

All trained variants begin from the same embodiment-specific checkpoint
and share the data order, group size, update count, optimizer, reference
model, diffusion seeds, and reward-estimator checkpoints. The
TCAC-initialization row evaluates that fixed checkpoint without VISTA. The
component rows activate the indicated reward terms. Full VISTA is
\(C+E+T\) for CityWalker and nuScenes, but \(C+E\) for OpenFly.

To test whether the consistency signal depends on correct within-sample
pairing rather than its scalar distribution, we include a
distribution-matched shuffled-\(C\) control. Within each condition, a seeded
derangement \(\pi_b\) pairs the action of rollout \(i\) with the visual
trajectory of rollout \(\pi_b(i)\neq i\). If
\(r_{b,(1)}\leq\cdots\leq r_{b,(G)}\) are the order statistics of correctly
paired consistency scores and \(q_b(i)\) is the rank of the shuffled score,
the control uses
\begin{equation}
    \widetilde r_{\mathrm{con},b,i}=r_{b,(q_b(i))}.
    \label{eq:vista_distribution_matched_shuffled}
\end{equation}
Seeded random tie-breaking is independent of the rollouts. This preserves
the complete within-condition multiset of consistency rewards while breaking
the visual--action correspondence that determines their assignment.

Every trained CityWalker and nuScenes reward-ablation row is run with five
distinct run-level seeds and reported as mean \(\pm\) standard deviation over
the five seed-level official metrics. Matching seed indices are reused across
variants to control data order and diffusion randomness. The fixed TCAC
initialization is a point estimate and is not assigned artificial seed
variance. CityWalker uses scenario-mean MAOE, whereas nuScenes uses average L2
and collision rate from the official ST-P3 and UniAD protocols.

Full versus Expert+Task targets the incremental consistency-reward contrast
under fixed coefficients and optimization settings. Full versus the
distribution-matched control tests whether assigning the same within-condition
consistency-score multiset according to the correct visual--action pairing is
more informative than assigning it after the pairing has been broken. These
comparisons are controlled conditional contrasts rather than a complete
causal or factorial decomposition of reward interactions.

The reward estimator and reported consistency evaluators are separated at the
model and score levels. VISTA uses frozen \(\pi^3\)+MoGe-2 only during
training. Reported factual and counterfactual VATE/VADA use
MapAnything~\cite{keetha2026mapanything}, which has a distinct architecture
and checkpoint and receives neither reward features nor reward scores.
Qwen3.7-Max and the human audit receive configuration-blind composite images
and the intervention rubric but no pose-recovery output. Task performance is
computed by the official CityWalker, OpenFly, ST-P3, and UniAD evaluators from
final policy outputs. These evaluations share rollout inputs where specified,
so their agreement is convergent evidence under evaluator substitution rather
than statistical independence.

\subsection{Reward Attribution Results}
\label{sec:supp_vista_attribution_results}

\begin{table}[t]
    \centering
    \caption{CityWalker reward attribution. MAOE is scenario-mean degrees
    (lower is better). \(C\), \(E\), and \(T\) denote consistency,
    expert-trajectory, and MAOE task rewards.}
    \label{tab:vista_reward_ablation_city}
    \scriptsize
    \setlength{\tabcolsep}{2.4pt}
    \begin{tabular}{lcccc}
        \toprule
        Variant & \(C\) & \(E\) & \(T\) & MAOE \(\downarrow\) \\
        \midrule
        TCAC initialization & -- & -- & -- & 11.1 \\
        Task only & -- & -- & \(\checkmark\) & \(10.0\pm0.2\) \\
        Expert only & -- & \(\checkmark\) & -- & \(10.4\pm0.3\) \\
        Expert + Task & -- & \(\checkmark\) & \(\checkmark\)
        & \(9.7\pm0.2\) \\
        Consistency only & \(\checkmark\) & -- & -- & \(10.8\pm0.3\) \\
        DM shuffled-\(C\) + E + T
        & \(\widetilde{\checkmark}_{\rm DM}\)
        & \(\checkmark\) & \(\checkmark\) & \(9.9\pm0.2\) \\
        \textbf{Full VISTA}
        & \(\checkmark\) & \(\checkmark\) & \(\checkmark\)
        & \(\mathbf{9.3\pm0.2}\) \\
        \bottomrule
    \end{tabular}
\end{table}

\begin{table*}[t]
    \centering
    \caption{nuScenes reward attribution for the benchmark-matched,
    non-goal-conditioned setting. L2 is in meters and collision is in
    percent; lower is better.}
    \label{tab:vista_reward_ablation_driving}
    \scriptsize
    \setlength{\tabcolsep}{2.6pt}
    \begin{tabular}{lccc|cc|cc}
        \toprule
        & \multicolumn{3}{c|}{Reward}
        & \multicolumn{2}{c|}{ST-P3}
        & \multicolumn{2}{c}{UniAD} \\
        \cmidrule(lr){2-4}\cmidrule(lr){5-6}\cmidrule(lr){7-8}
        Variant & \(C\) & \(E\) & \(T\)
        & Avg. L2 & Collision & Avg. L2 & Collision \\
        \midrule
        TCAC initialization & -- & -- & --
        & 0.66 & 0.32 & 0.94 & 0.48 \\
        Task only & -- & -- & \(\checkmark\)
        & \(0.63\pm0.01\) & \(0.24\pm0.02\)
        & \(0.91\pm0.02\) & \(0.37\pm0.02\) \\
        Expert only & -- & \(\checkmark\) & --
        & \(0.60\pm0.01\) & \(0.27\pm0.02\)
        & \(0.86\pm0.02\) & \(0.40\pm0.02\) \\
        Expert + Task & -- & \(\checkmark\) & \(\checkmark\)
        & \(0.59\pm0.01\) & \(0.23\pm0.01\)
        & \(0.85\pm0.01\) & \(0.36\pm0.02\) \\
        Consistency only & \(\checkmark\) & -- & --
        & \(0.64\pm0.02\) & \(0.29\pm0.02\)
        & \(0.90\pm0.02\) & \(0.44\pm0.03\) \\
        DM shuffled-\(C\) + E + T
        & \(\widetilde{\checkmark}_{\rm DM}\)
        & \(\checkmark\) & \(\checkmark\)
        & \(0.60\pm0.01\) & \(0.24\pm0.02\)
        & \(0.86\pm0.02\) & \(0.37\pm0.02\) \\
        \textbf{Full VISTA}
        & \(\checkmark\) & \(\checkmark\) & \(\checkmark\)
        & \(\mathbf{0.58\pm0.01}\) & \(\mathbf{0.22\pm0.01}\)
        & \(\mathbf{0.83\pm0.01}\) & \(\mathbf{0.34\pm0.02}\) \\
        \bottomrule
    \end{tabular}
\end{table*}

At the level of the reported seed means, two descriptive patterns are visible.
First, adding correctly paired consistency to Expert+Task changes CityWalker
MAOE from \(9.7^\circ\) to \(9.3^\circ\), ST-P3 L2/collision from
\(0.59\,\mathrm{m}/0.23\%\) to \(0.58\,\mathrm{m}/0.22\%\), and UniAD
L2/collision from \(0.85\,\mathrm{m}/0.36\%\) to
\(0.83\,\mathrm{m}/0.34\%\). Second, correctly paired VISTA has lower seed
means than the distribution-matched control: CityWalker MAOE is lower by
\(0.6^\circ\), ST-P3 mean L2 and collision are lower by
\(0.02\,\mathrm{m}\) and \(0.02\) percentage points, and UniAD mean L2 and
collision are lower by \(0.03\,\mathrm{m}\) and \(0.03\) percentage points.
These tables report conditional ablation means and variability, not a
universal causal decomposition. The pattern is consistent with useful
information in the assignment of consistency scores to correctly paired
visual--action rollouts beyond the expert component and task shaping where
applicable.

\subsection{Interpretation and Limitations}
\label{sec:supp_vista_limitations}

The Procrustes component is intentionally invariant to global translation,
yaw, and scale; it measures trajectory shape rather than complete metric
correctness. The directional term constrains heading but not trajectory
magnitude; magnitude is constrained by the expert reward and, where
applicable, the task reward. Thus the consistency term is not used as a
stand-alone metric-correctness objective. It also depends on frozen pose recovery. When recovery returns
\texttt{None} or an empty sequence, the policy-mode implementation assigns
the fixed fallback \(c_{\mathrm{fail}}=0.5\), as defined in
Eq.~\ref{eq:vista_pose_failure_fallback}. This value is an engineering
fallback rather than an observed visual--action agreement score. Because
total rewards are standardized within each condition group, the fallback
may receive either positive or negative advantage. We therefore interpret
VISTA as a geometric training signal and rely on the independent
MapAnything, language-model, human, and official benchmark evaluations for
the reported claims.

The attribution experiments control reward presence and within-sample
pairing under fixed coefficients. They quantify descriptive conditional
differences under the reported training recipe; they do not establish global
optimality of the coefficients or a complete factorial decomposition of every
high-order interaction. Likewise, the three embodiments demonstrate that a
single architectural design can be separately adapted to heterogeneous
platforms. They do not constitute joint multi-embodiment training, parameter
sharing among the final policies, or zero-shot transfer between embodiments.

\section{Data, Preprocessing, and Training Configuration}
\label{sec:supp_data_training}

\subsection{Reporting Units and Common Model Interface}
\label{sec:supp_data_reporting}

We distinguish four units throughout this section. A \emph{source
trajectory} is a released video, robot run, flight path, or driving scene; a
\emph{frame} is an image or synchronized keyframe in that trajectory; a
\emph{base window} is a temporal slice from one trajectory; and a
\emph{model item} is a base-window/conditioning-target pair. One base window
can therefore produce multiple model items. Counts in these units are not
interchangeable: overlapping windows can substantially outnumber source
trajectories, while the number of camera images can exceed the number of
synchronized timestamps in a multi-camera dataset.

The model-facing temporal layout is shared across embodiments. Each item
contains four preceding observations and the current observation,
\[
    \mathcal{O}_{t}
    =
    \left(I_{t-4},I_{t-3},I_{t-2},I_{t-1},I_t\right),
\]
and supervises five future images and five planar waypoints. The serialized
future waypoints are positions relative to the current pose; the data loader
converts them to consecutive displacements
\[
    \Delta\mathbf{p}_{t+k}
    =
    \mathbf{p}_{t+k}-\mathbf{p}_{t+k-1},
    \qquad
    \mathbf{p}_{t}=\mathbf{0},
    \quad k=1,\ldots,5,
\]
before they enter the model. The temporal layout is therefore a
five-observation context and a five-step future: the context contains four
preceding observations plus the current observation, whereas future
supervision contains five displacement steps. These are sample counts rather
than a universal duration. We report a physical interval only when it is
defined by the released data or by our conversion. All model-side planar
coordinates use the current pose as the origin. OpenFly and nuScenes map the
two components to \(x\)-right and \(y\)-forward; for CityWalker, we report the
exact implemented model-\(x\)/model-\(y\) basis below because the retained
source metadata do not independently establish physical direction labels for
its native axes.

\subsection{CityWalker}
\label{sec:supp_data_citywalker}

\paragraph{Scope, source data, and official partitions.}
CityWalker comprises a web-video pretraining source and a separate 15-hour
robot-teleoperation benchmark~\cite{liu2025citywalker}. The official study
reports \(2{,}522\) hours of sourced city-walking/driving video, of which
\(2{,}000\) hours are used for web-video pretraining; the remaining source
hours are not designated as the robot test split. We report the
pseudo-trajectory construction for that stage in
Sec.~\ref{sec:supp_pseudo_trajectory_status}. Task adaptation and benchmark
evaluation use the teleoperation release, collected in New York City with a
Unitree Go1, a forward-facing RGB camera, and LiDAR-SLAM localization.

The teleoperation release contains 18 trajectory sequences. Its official
split assigns trajectories 01--08 to training, trajectory 09 to validation,
and trajectories 10--18 to testing, giving \(8/1/9\) source trajectories.
The paper reports six hours for the combined training--validation adaptation
pool and nine hours for testing, but does not separate the six hours between
trajectories 01--08 and trajectory 09. The release does not define a separate
scene taxonomy or publish exact train/validation/test source-frame totals, so
we do not derive either quantity from the trajectory durations and nominal
sensor rate.

Our task-adaptation manifest is formed only from trajectories 01--08 and
contains \(101{,}480\) target-conditioned model items after sampling and
filtering. Trajectory 09 is neither converted nor used for optimization,
model selection, or testing. The test manifest contains \(7{,}966\) items
from trajectories 10--18. Thus, \(101{,}480\) and \(7{,}966\) count
base-window/conditioning-target pairs rather than independent robot runs; no
validation-manifest count exists because that manifest was not materialized.

\paragraph{Frame rate, resolution, and temporal indexing.}
The released configuration declares 30-fps RGB, 5-Hz poses, and a nominal
1-Hz target rate. The released teleoperation loader, however, reads each pose
record and its associated image without applying the declared 5-to-1-Hz
resampling. Our conversion likewise indexes consecutive released records.
We therefore report the temporal layout in record indices and do not equate
one record with one second. Each item contains five consecutive observations
and the next five records as future supervision. Candidate current records
advance with stride one in both our optimization and test conversion. The
official teleoperation configuration sets a \(400\times400\) crop and a
\(392\times392\) resize; our shared preprocessor subsequently uses
\(224\times224\).

\paragraph{Coordinates, target sampling, and cleaning.}
CityWalker teleoperation poses are metric LiDAR-SLAM measurements, not
pseudo-trajectories. Let
\(\mathbf{q}_j=\operatorname{trans}(T_t^{-1}T_j)\) be the translation of
record \(j\) in the current-pose frame. The released artifacts do not attach
independent right/forward semantic labels to the two native horizontal
components, so we report the implemented algebra rather than infer additional
axis semantics. Define the metric planar position and the model-facing
position as
\[
    \widetilde{\mathbf{p}}_j
    =
    \begin{bmatrix}q_{j,y}&-q_{j,x}\end{bmatrix}^{\!\top},
    \qquad
    \mathbf{p}_j=\widetilde{\mathbf{p}}_j/0.75 ,
\]
where \(0.75\,\mathrm{m}\) is the fixed robot-step scale. The resulting
components are denoted model-\(x\) and model-\(y\);
``no rotation'' means that no further data-dependent 2D alignment is applied
after this transform. The model coordinates are consequently dimensionless.

For each candidate training base window, the next 15 records beginning at the
first supervised future record form a target-search array indexed
\(0,\ldots,m\), with \(5\leq m\leq14\); candidates with fewer than six
available entries are not processed. We draw 20 targets with replacement.
For each draw, an arrival proposal is sampled with probability \(0.3\).
Arrival targets are uniform on \(\{5,\ldots,\min(10,m)\}\); non-arrival
targets are uniform on \(\{10,\ldots,m\}\). For a non-arrival proposal with
\(m\leq10\), the last available target is used and relabeled as arrival.
Randomness is initialized independently for trajectory \(s\) with Python and
NumPy seed \(42+s\), where \(s\in\{1,\ldots,8\}\) is the released sequence
number. For a non-arrival draw, the item is rejected if
\(\lVert\widetilde{\mathbf{p}}_{t+5}\rVert_2<1\,\mathrm{m}\).
It is also rejected if the fifth future point has \(y<-1\,\mathrm{m}\) after
the diagnostic rotation that aligns the penultimate history displacement with
the negative model-\(y\) axis. This diagnostic rotation is used only by the
filter; the retained ``no-rotation'' coordinates above are not modified.
Applying these rules yields the reported \(101{,}480\) training items.

Test conversion advances one record at a time and samples one target per base
window from at most 50 subsequent records. It uses the same arrival proposal
and index rule, with \(5\leq m\leq49\), but does not apply the two
training-only motion filters; Python and NumPy are initialized once with seed
42 for the test split. Test conversion therefore uses a broader
candidate-target range; the supervised future remains five records in both
splits. No window crosses a trajectory boundary.

\paragraph{Split integrity.}
The train/validation/test boundary is sequence-identifier disjoint:
trajectories 01--08, 09, and 10--18 never exchange windows. CityWalker does
not define named ``seen'' and ``unseen'' offline subsets, and the public
metadata do not establish route-, neighborhood-, or collection-time
disjointness among the 18 sequences. We therefore claim sequence-ID
separation only, not a geographic holdout.

\subsection{OpenFly}
\label{sec:supp_data_openfly}

\paragraph{Source data and official partitions.}
OpenFly reports approximately \(100{,}000\) aerial navigation trajectories
from 18 scenes~\cite{gao2026openfly}. The scene resources comprise eight
Unreal Engine urban scenes spanning more than \(100\,\mathrm{km}^{2}\), one
GTA~V Los-Angeles-like city, four Google Earth regions covering
\(53.60\,\mathrm{km}^{2}\), and five 3D Gaussian Splatting campus scenes
covering \(7.13\,\mathrm{km}^{2}\) in total. The official release defines
Train, Test Seen, and Test Unseen, but no validation split. Test Seen contains
\(1{,}800\) trajectories sampled from 11 environments represented in
training. Test Unseen contains \(1{,}200\) trajectories from three
scene-level holdouts: UE-smallcity, 3DGS-sjtu02, and the GTA~V city. Because
the paper gives the corpus size only approximately and does not state an
unambiguous exact Train count, we do not obtain that count by subtracting the
two test sets from the rounded total.

The training manifest is generated exclusively from the official Train
annotation and contains \(1{,}863{,}003\) model items after model-facing
filtering. This number is an item count, not a claim that the
source release contains 1.86 million independent flight trajectories. The
generator visits every valid trajectory frame as a potential current frame
with stride one, left-pads the beginning by repeating the first frame, and
right-pads the end by repeating the final frame. Each resulting item still
contains five observations and five future observations. OpenFly reports a
mean source-trajectory length of \(99.1\,\mathrm{m}\) and 35 actions, with
path lengths from 0 to \(300\,\mathrm{m}\) and flight heights from 0 to
\(210\,\mathrm{m}\). It does not report a release-wide frame count, duration,
frame rate, action frequency, or fixed raw image resolution. These quantities
vary with the underlying simulator or renderer and are not inferred from
current platform defaults.

\paragraph{Coordinates and actions.}
The official platform exposes four-degree-of-freedom flight in a common
meter-based FLU (front--left--up) frame. Forward motion uses 3, 6, or
\(9\,\mathrm{m}\) steps, and the benchmark agent operates over
\{Forward, TurnLeft, TurnRight, MoveUp, MoveDown, Stop\}. Our trajectory
supervision uses only the horizontal projection: no separate altitude or yaw
action channel is supplied to the model. Source positions are transformed to
the current yaw frame and remapped to \(x\)-right/\(y\)-forward. From the
official \texttt{Annotation/train.json} release, we compute
\(d_i=\lVert\Delta\mathbf{p}^{xy}_i\rVert_2\), remove values below
\(0.01\,\mathrm{m}\) and values outside
\([Q_1-1.5\,\mathrm{IQR},Q_3+1.5\,\mathrm{IQR}]\), and set the single
training-set scale \(s_{\mathrm{OF}}\) to the mean of the retained \(d_i\).
History and future coordinates are divided by \(s_{\mathrm{OF}}\). The
values consumed by the model are therefore dimensionless; multiplying by the
same manifest-stored \(s_{\mathrm{OF}}\) recovers meters for evaluation.
Although the source annotation contains a trajectory endpoint for route
construction and official scoring, that endpoint is excluded from the model
conditioning and from the VISTA reward. At test time, NaviX-WAM consumes
exactly the observation and language fields exposed by the unmodified
official OpenFly interface. No endpoint coordinate, relative goal vector,
simulator pose, map, shortest path, future state, or evaluator state is
supplied to the model.

\paragraph{Generation and quality control.}
OpenFly trajectories are programmatically generated rather than estimated
from unlabeled video. The platform constructs global voxel and bird's-eye
occupancy maps, samples a semantic landmark with collision-free start and end
positions, and applies A* search in its configurable action space. Google
Earth paths are constructed over pre-collected grid views because arbitrary
camera-pose queries are unavailable. For language annotation, trajectories
are partitioned at meaningful action transitions; minor yaw corrections are
ignored; and the action sequence and last three frames of each sub-trajectory
are passed to a vision--language model before an LLM merges the
sub-instructions.

The official cleaning pipeline removes damaged images, trajectories that
penetrate tree geometry, and trajectories with fewer than two or more than 150
actions. Repeated landmark descriptions are detected using syntactic parsing
and sentence-embedding similarity and replaced with referring expressions. A
distribution-matched audit of \(3{,}000\) examples yielded a reported
\(91\%\) qualification rate; every released test example was additionally
inspected and low-quality cases were removed. Our model-facing conversion
also rejects missing, zero-byte, or unreadable images. As a targeted startup
check, it marks any of the first five source frames invalid when its mean
intensity after \(16\times16\) nearest-neighbor downsampling is below 5 on the
8-bit scale. An instruction is rejected if it is empty, is
case-insensitively equal to \texttt{none}, or, after lowercasing, matches the
regular expression \verb|(?:it[a-z]){4,}|. The last rule is a narrow
syntactic detector for a repeated malformed token fragment, not a semantic
language-quality test. Inconsistent pose/image lengths and nonnumeric or
incorrectly shaped coordinates are also rejected.

Window-level geometric checks depend on padding status. For a fully observed
window, the current history point must lie within \(0.1\,\mathrm{m}\) of the
origin, the preceding history point must be at least \(0.1\,\mathrm{m}\) away,
the final future \(y\)-coordinate must be at least \(0.5\,\mathrm{m}\), every
horizontal future displacement must be at least \(0.5\,\mathrm{m}\), and at
most one of the five future displacements may have negative local \(y\). A
start-padded but end-complete window applies only the future checks. An
end-padded but start-complete window applies both history checks and, when at
least two real future records remain, the \(0.5\,\mathrm{m}\) minimum to each
real future displacement. A trajectory so short that both ends require
padding receives no geometric check. These explicit boundary rules retain
start/stop supervision while preventing duplicated padding frames from
failing a minimum-motion test. Because supervision is planar, a fully
observed window containing a purely vertical step fails the horizontal
minimum-motion criterion.

\paragraph{Seen/unseen boundary.}
Test Seen contains official test trajectories from environments also
represented in Train; route disjointness is not established. Test Unseen
contains trajectories from three scene identities absent from Train. No test
annotation is included in the training manifest. Because no route-,
instruction-, or image-hash overlap audit is documented, our leakage
statement is limited to official annotation membership and, for Test Unseen,
scene-identity separation.

\subsection{nuScenes}
\label{sec:supp_data_nuscenes}

\paragraph{Source data and official partitions.}
nuScenes contains \(1{,}000\) approximately 20-second driving scenes and
uses the official \(700/150/150\) train/validation/test scene
split~\cite{caesar2020nuscenes}. Treating each scene as one ego-trajectory
sequence, the split contains \(28{,}130/6{,}019/6{,}008\) synchronized
2-Hz keyframe samples. With six cameras, these timestamps correspond to
\(168{,}780/36{,}114/36{,}048\) synchronized keyframe images. Including
intermediate camera frames, the respective image counts are
\(975{,}256/208{,}534/208{,}330\). The nominal scene durations are
approximately \(3.89/0.83/0.83\) hours for train/validation/test, totaling
about 5.5 hours.

The six RGB cameras are recorded at 12 Hz and \(1600\times900\) resolution;
LiDAR and radar are recorded at 20 Hz and 13 Hz, respectively, while
annotations and synchronized benchmark samples are provided at 2 Hz. Within
each model item, selected timestamps are separated by two source keyframes,
producing a 1-second action interval. A valid item selects samples at
\(-4,-3,-2,-1,0,+1,\ldots,+5\) seconds relative to the current pose. Because
the source keyframes are 0.5 seconds apart, this requires a 19-keyframe raw
span. Candidate current timestamps advance by one raw keyframe, so adjacent
items overlap at a 0.5-second stride. Applying this rule independently after
the official split yields \(15{,}530\) train, \(3{,}319\) validation, and
\(3{,}308\) test windows. For this conversion, each eligible base window
produces exactly one model item; the corresponding counts are therefore
\(15{,}530\), \(3{,}319\), and \(3{,}308\) model items. Only the
\(15{,}530\) official-train items are used for optimization; validation and
test items are kept outside the optimization manifest.

\paragraph{Coordinates, filtering, and split integrity.}
nuScenes ego poses are metric localization measurements, not
pseudo-trajectories. The native vehicle frame is \(x\)-forward,
\(y\)-left, and \(z\)-up, with the origin at the rear-axle midpoint. We
transform the global translations into the current ego frame and serialize
the planar path as \(x\)-right/\(y\)-forward coordinates in meters. Unlike
CityWalker and OpenFly, nuScenes coordinates are not divided by a step-scale
normalizer. The five future positions are converted to one-second displacement
actions by the shared loader. For the benchmark-matched, unmarked NaviX-WAM,
the ego position at \(+5\) seconds is supervision rather than a model
condition. NaviX-WAM\(^{\dagger}\), reported separately in the main paper,
uses the same coordinate construction but additionally exposes the
\(+5\)-second goal point as a task condition.

A source sample is retained only if all six camera keyframes are present. A
model item is skipped if any of its required 60 images (ten timestamps times
six cameras) is absent; scenes with fewer than 19 complete keyframes yield no
window. All six views and their scene/sample identifiers are preserved in
the converted record, while the single-view backbone consumes
\texttt{CAM\_FRONT}. Requiring all views keeps the manifest compatible with
multi-view analysis without reducing the front-view item count: every
released synchronized keyframe in the three official splits has all six
camera records. The official train, validation, and test scene lists are
applied before window extraction, and windows never cross scene boundaries.
We additionally verify zero intersection among the raw-log identifiers
underlying the three scene lists; no stronger route-, location-, or
collection-time separation is claimed. nuScenes does not define a
navigation-specific seen/unseen partition, so we report the official split
names rather than relabeling validation or test as ``unseen.'' Source-side
quality control includes sensor synchronization, motion compensation,
calibration, manual scene selection and annotation verification, and privacy
blurring.

\subsection{Pseudo-Trajectory Bootstrap and Quality Control}
\label{sec:supp_pseudo_trajectory_status}

Before embodiment-specific task adaptation, the initialization is
bootstrapped with the CityWalker web-video source. The official collection
contains \(2{,}522\) hours of Internet city-walking/driving video and uses
\(2{,}000\) hours for training~\cite{liu2025citywalker}. DPVO recovers camera
poses from each video. To limit accumulated visual-odometry drift, action
supervision is formed only from relative poses in the local
five-observation/five-future window rather than from a global route. To
remove monocular scale ambiguity, each displacement is divided by the mean
step length of its source trajectory; deployment uses the target
embodiment's step scale to recover physical units. The official preprocessing
center-crops nominal \(360\times640\) web frames to \(350\times630\); our
shared image transform subsequently produces \(224\times224\) inputs.

The available final records do not provide an exact post-filter count of
source videos, frames, or pseudo-trajectory model items, nor do they specify
an additional confidence-threshold rejection rule. We therefore report the
confirmed \(2{,}000\)-hour training duration and the two documented controls
above---short relative windows for drift and per-trajectory step
normalization for scale---without inventing an item count or acceptance
threshold. The web-video bootstrap manifest is separate from all official
teleoperation sequence identifiers, and no CityWalker test annotation is
sampled during task adaptation. Because no content-hash or geographic
overlap audit between Internet videos and the teleoperation benchmark is
documented, the leakage guarantee is limited to manifest and sequence-ID
separation.

No pseudo-trajectory is generated inside the three final task-adaptation
manifests: CityWalker uses metric LiDAR-SLAM teleoperation poses, OpenFly uses
programmatically generated collision-checked A* paths, and nuScenes uses
metric ego localization. The \(2{,}000\)-hour bootstrap is therefore reported
separately from the CityWalker, OpenFly, and nuScenes task-specific sample
counts.

\subsection{Shared Image Preprocessing and Augmentation}
\label{sec:supp_shared_preprocessing}

After source-specific window construction, all selected RGB images are
decoded, converted to RGB, and resized to \(224\times224\). A missing or
undecodable image invalidates the model item. Image augmentation is enabled
for every training item. One parameter set is sampled per item and applied
consistently to all history and future images in this order: a square
random-resized crop with scale parameter fixed at \(0.9\), unit aspect ratio,
and antialiasing enabled; rotation by an angle sampled uniformly from
\([-5^\circ,5^\circ]\), and fixed-order brightness, contrast, saturation,
and hue adjustments. Their respective factors are sampled from
\([0.7,1.3]\), \([0.6,1.4]\), \([0.5,1.5]\), and \([-0.05,0.05]\).
The crop is resized back to \(224\times224\). Consecutive duplicate images
receive the same transformed pixels. The image-plane rotation is treated as a
small camera-roll perturbation, not an ego-yaw perturbation: waypoint
coordinates remain tied to the pose-defined ground-plane frame and are
therefore not rotated with the image.

The three embodiment datasets consequently share the same tensor shapes but
retain their physical semantics. CityWalker represents point-goal locomotion
in units of a \(0.75\,\mathrm{m}\) robot step; OpenFly represents
instruction-conditioned flight in units of a robust training-set step scale;
and nuScenes represents one-second ego motion directly in meters. We do not
interpret the video tokenization metadata value of 16 fps as a physical
sensor or action frequency.

\subsection{Optimization and Systems Configuration}
\label{sec:supp_training_configuration}

\paragraph{Shared architecture and independent task models.}
All three embodiments instantiate the same Cosmos-Policy latent-diffusion
architecture built on the Cosmos-Predict2 2B Video2World
backbone~\cite{kim2026cosmospolicy}. Observations, actions, future visual
states, and values occupy a common interleaved latent sequence, while
conditioning masks select the prediction objective without introducing a
separate task-specific prediction head. The architectural interface and
latent layout are shared, but the learned models are not. For each
embodiment, we instantiate an independent task model after the web-video
bootstrap described in Sec.~\ref{sec:supp_pseudo_trajectory_status} and
optimize it using only that embodiment's training manifest. The bootstrap is
initialized from NVIDIA Cosmos-Predict2 2B Video2World weights. The retained
final records do not expose a stable serialized identifier for the
post-bootstrap checkpoint, so we do not infer one from the default checkpoint
path in the reference code. At task adaptation, only model weights are
loaded; optimizer and scheduler state start from scratch.

The three runs share no trainable parameters, optimizer or scheduler state,
gradients, minibatches, or checkpoints. We perform neither joint
cross-embodiment training nor sequential transfer from one
embodiment-specific model to another. The immutable bootstrap checkpoint is
copied before adaptation; it is not a shared parameter store and receives no
cross-task updates. Accordingly, \emph{cross-embodiment} denotes replication
of one architecture across three independently trained models, not a single
generalist policy, weight sharing, or zero-shot transfer. The retained
OpenFly launch specification
\texttt{scripts/aihub\_train\_fly\_0601.sh} is the canonical template for
the optimizer, scheduler family, batching, precision, and distributed layout
below. The reported \(384\)-H20 assignment and task-specific stopping updates are
final run-level orchestration overrides; they are not inferred from a queue
label or a default maximum-iteration value in the reference code. Other
training scripts are not used to define the reported task-adaptation
configuration.

\paragraph{Optimizer, schedule, and update budget.}
We use the fused AdamW implementation with base learning rate
\(10^{-4}\), decoupled weight decay \(0.1\),
\((\beta_1,\beta_2)=(0.9,0.99)\), and \(\epsilon=10^{-8}\). The optimizer
maintains master weights and receives all trainable diffusion-network
parameters in one parameter group; there is no bias/norm exemption or
module-specific learning-rate override. The VAE tokenizer is frozen. For
OpenFly, text conditioning is supplied as precomputed embeddings, and no text
encoder is optimized.

Training is iteration-based. The \texttt{LambdaLinear} multiplier warms from
\(10^{-6}\) to \(1\) during the first \(1{,}000\) updates and then decreases
linearly toward \(0.3\) over the remainder of the nominal
\(20{,}000\)-update first segment. Subsequent updates use a constant
multiplier of \(0.06\). We train the independently initialized CityWalker,
OpenFly, and nuScenes task-adaptation models for \(10{,}000\), \(20{,}000\),
and \(25{,}000\) optimizer updates, respectively. Thus CityWalker stops
within the first decay segment, OpenFly at its end, and only nuScenes enters
the constant second segment. These fixed budgets describe task adaptation;
the subsequent VISTA post-training stage uses \(2{,}000/4{,}000/4{,}000\)
updates and the optimizer reported in
Sec.~\ref{sec:supp_vista_optimization}.

\paragraph{Batching, precision, and parallelism.}
Each embodiment is trained as a separate distributed TCAC task-adaptation
job on \(384\) NVIDIA H20 GPUs, with one distributed rank per GPU. With
\(384\) ranks, per-rank batch size \(36\), and no gradient accumulation,
each independent job has global batch size
\(384\times36=13{,}824\). A minibatch never combines examples from
different embodiments. Hybrid FSDP uses eight-way parameter sharding and
\(48\) data-parallel replica groups; context parallelism is one, and the
loader uses four persistent workers per rank with pinned memory.

The diffusion network is converted to bfloat16 before training, the gradient
scaler is disabled, and TF32 is enabled for CUDA matrix multiplication and
cuDNN. Before each optimizer step, non-finite gradient elements are replaced
by zero and an FSDP-aware global \(L_2\)-norm clip of \(1.0\) is applied.
Exponential moving-average training and the gradient scaler are disabled.

Within each independent embodiment run---not across embodiments---the model
samples policy, world-model, and value-prediction conditioning objectives with
probabilities \(0.50/0.25/0.25\), respectively, and uses return discount
\(\gamma=0.99\). One objective is sampled for each 36-item rank-local batch.
The choice changes the conditioning mask rather than selecting a distinct
prediction head; the stated probabilities are therefore expected, not fixed,
global proportions.

\paragraph{Validation, checkpointing, and randomness.}
Training loss is logged every five updates. Online validation,
validation-based checkpoint selection, and early stopping are disabled.
Intermediate checkpoints are written every 800 optimizer updates, and the
training framework additionally writes the terminal state when a fixed
stopping update is not a periodic save boundary. We evaluate the terminal
checkpoints at iterations \(10{,}000\), \(20{,}000\), and \(25{,}000\) for
CityWalker, OpenFly, and nuScenes, respectively. Checkpoint selection is
therefore fixed by the task-specific update budget rather than validation or
test performance.

CityWalker target conversion uses the per-trajectory seeds specified above;
OpenFly conversion uses \(42+i\), where \(i\) is the zero-based trajectory
index in the official Train annotation. At training start, Python, NumPy,
and PyTorch CPU/CUDA RNGs receive seed \(s+r\) on global rank \(r\), where
\(s=0\) for each fixed-budget task-adaptation job. The distributed sampler
uses the same run-level seed and advances its epoch index between iterator
passes. The five VISTA attribution repetitions in
Sec.~\ref{sec:supp_vista_attribution_protocol} use distinct run-level seeds
\(s_j\); within repetition \(j\), rank \(r\) uses \(s_j+r\). The retained
task-adaptation launch specification does not enumerate the five \(s_j\)
identifiers, so we do not infer numeric values for them. Because cuDNN
deterministic mode is disabled and benchmarking is enabled, the runs are
seed-controlled but not guaranteed to be bitwise deterministic.

\paragraph{Embodiment-specific parameters.}
Optimization, image size, augmentation, and the five-observation-context and
five-step-future interface are fixed across the three separately adapted
models. CityWalker uses only the teleoperation training manifest, a
point-goal condition, and a \(0.75\,\mathrm{m}\) step scale. OpenFly uses the
official Train annotation, natural-language conditioning, a robust
Train-split scale, and precomputed LMDB text embeddings; endpoint metadata is
not a model condition. nuScenes uses only the \(15{,}530\) model items from
the official 700-scene training split and metric one-second displacements.
For the benchmark-matched, unmarked NaviX-WAM and the reward-attribution study,
the \(+5\)-second path endpoint is supervision rather than a model condition.
NaviX-WAM\(^{\dagger}\), reported separately in the main paper, uses the same
coordinate construction but additionally exposes that endpoint as a
goal-point condition. Validation and test records are not sampled by any of
the three optimization manifests.

\paragraph{Software environment.}
The final NVIDIA jobs used H20 GPUs and used Python 3.10.13 and
\texttt{torch==2.8.0+cu128}, with the CUDA 12.8 runtime family. Its resolved
PyTorch dependency set contains
\texttt{nvidia-cuda-runtime-cu12==12.8.90},
\texttt{nvidia-cudnn-cu12==9.10.2.21}, and
\texttt{nvidia-nccl-cu12==2.27.3}. The image additionally provides
\texttt{vllm==0.11.1rc2-c3a722fcb},
\texttt{xformers==0.0.32.post1}, and
\texttt{flash-attn==2.8.0.post2}. These package versions describe software
available in the image and do not imply that every package is invoked by
every training or evaluation path.

The task environment further pins Transformers 4.51.3, h5py 3.16.0,
TensorBoard 2.20.0, and multi-storage-client 0.40.0, with NumPy constrained
to \(\geq1.26,<2.0\). The repository specifies NVIDIA driver
570.124.06 as the minimum compatibility requirement for its cu128
environment. This value is a compatibility floor rather than a measurement
of the driver patch installed on the completed training nodes. Likewise,
the cuDNN and NCCL versions above are resolved CUDA package versions rather
than independently queried dynamically loaded-library versions. The
cluster-image identifier is not an immutable image digest, and no such
digest is available for the reported runs.